\pdfoutput=1
\documentclass{article}

\usepackage[T1]{fontenc}
\usepackage{microtype}
\usepackage{graphicx}
\usepackage{subcaption}
\usepackage{booktabs}
\usepackage{multirow}
\usepackage{array}
\usepackage{enumitem}
\usepackage{xcolor}
\usepackage{hyperref}

\usepackage[preprint]{icml2026}
\hypersetup{pdfsubject={}}

\usepackage{amsmath}
\usepackage{amssymb}
\usepackage{mathtools}
\usepackage{amsthm}
\usepackage{bm}
\usepackage{siunitx}
\usepackage{needspace}
\usepackage{placeins}
\usepackage{algorithm}
\usepackage{algorithmic}
\usepackage[capitalize,noabbrev]{cleveref}
\usepackage{xurl}

\makeatletter\@secpenalty=0\makeatother
\definecolor{tbdcolor}{RGB}{204,51,17}

\definecolor{petercolor}{RGB}{0,102,170}



\newcommand{\isla}{ISLA}
\newcommand{\aerozoo}{AeroZoo}
\newcommand{\drivaerml}{DrivAerML}

\newcommand{\gpuname}{NVIDIA GB300 GPUs}
\newcommand{\gpuhours}{GB300-hours}
\newcommand{\gpuhour}{GB300-hour}

\newcommand{\epsU}{\varepsilon_U}
\newcommand{\epsp}{\varepsilon_p}
\newcommand{\Uref}{U_{\mathrm{ref}}}
\newcommand{\qref}{q_{\mathrm{ref}}}
\newcommand{\Smax}{S_{\max}}
\newcommand{\sdrun}{s_{\mathrm{run}}}
\newcommand{\sdchain}{s_{29}}
\newcommand{\sdend}{s_{\mathrm{ckpt}}}

\definecolor{tolblue}{HTML}{4477AA}
\definecolor{tolred}{HTML}{EE6677}
\definecolor{tolgreen}{HTML}{228833}
\definecolor{tolyellow}{HTML}{CCBB44}
\definecolor{tolcyan}{HTML}{66CCEE}
\definecolor{tolpurple}{HTML}{AA3377}
\definecolor{tolgrey}{HTML}{BBBBBB}

\graphicspath{{figures/}}

\icmltitlerunning{Count the Books, Not the Words}

\begin{document}

\twocolumn[
  \icmltitle{\texorpdfstring{Count the Books, Not the Words:\\
    Scaling Laws for Neural PDE Surrogates in Physics}{Count the Books, Not the Words:
    Scaling Laws for Neural PDE Surrogates in Physics}}

  \begin{icmlauthorlist}
    \icmlauthor{Peter D. Sharpe}{nv}
    \icmlauthor{Sanjay Choudhry}{nv}
  \end{icmlauthorlist}

  \icmlaffiliation{nv}{NVIDIA, Santa Clara, California, USA}
  \icmlcorrespondingauthor{Peter D. Sharpe}{psharpe@nvidia.com}

  \icmlkeywords{scaling laws, neural surrogates, computational fluid dynamics,
    compute-optimal training, negative results}

  \vskip 0.3in
]

\printAffiliationsAndNotice{}

\begin{abstract}
Language models have well-known scaling laws, popularized as ``Chinchilla-optimal scaling'': grow the
model with the data, at about 20 tokens per parameter.
We test the rule on \isla{}, a transformer for boundary-driven PDEs, trained at 1.3M to 1.05B
parameters on 7 to 2,011 simulation cases, \aerozoo{}'s 3D flow problems.
Counting each case's millions of volume mesh points (interior points) as tokens, the rule predicts a
640M-parameter model that grows with the data.
Instead, we find that parameters added by width stop helping early: at 12 layers and fixed steps, the error
stops improving beyond noise near 38M parameters at every training-set size.
This plateau holds with three seeds, retuned learning rates, stronger weight decay, a second
architecture, 48 layers, and a second dataset, \drivaerml{} (surface pressure).
Parameters added by depth help modestly: at width 384, 48 layers instead of 12 lower the error 7 to 9\%
at fixed steps at 489 and 2,011 cases, and 7\% at fixed compute at full data.
Ensembling is another scaling axis: an ensemble of three seeds lowers the error a further 7\% at fixed steps.
Counting points overstates the data, because the unit of data is the case.
With every boundary face kept, cutting each case to 20,000 interior points costs nothing measurable,
while removing the same number of points by dropping cases multiplies the error about 10 times.
We also build an exploratory model of the best use of a fixed budget for an accurate neural PDE
surrogate: at 12 layers, solving cases should take most of it until a dataset serves about
115 to 290 training runs; at 20 runs, \$10M buys 84,400 to 182,000 cases.
\end{abstract}

\section{Introduction}
\label{sec:intro}

A team that builds a dataset for a neural surrogate, a network trained to replace a numerical solver,
has to split a fixed budget.
It chooses how many simulation cases (one solved flow each) to solve, how fine a mesh to solve them
on, and how large a model to train on them.
For language models, scaling laws guide the optimal use of such resources
\citep{kaplan2020scaling,hoffmann2022training}.
The best known is Chinchilla's rule, named for the 70B-parameter model Chinchilla, which
\citet{hoffmann2022training} trained to test it: for a fixed compute budget, grow the model
with the data, at about 20 tokens per parameter.
Neural surrogates are now scaled the same way \citep{alkin2025abupt}, and a mesh with millions of
points looks like a long token sequence.

For \isla{} \citep{sharpe2026isla}, a transformer for boundary-driven PDEs, trained on 3D flow from
\aerozoo{} \citep{sharpe2026aerozoo}, we find a somewhat different answer: the model need not grow with the data, and
the budget should buy cases.
\aerozoo{}'s 2,011 training cases hold 12.6B interior points (the volume points where the flow is
predicted), 6.3M per case on average, and 1.27B boundary faces (faces of the surface mesh, the model's
input).
Counted as tokens, they make Chinchilla's rule predict a best model of 640M (points) or 65M (faces)
parameters, and the
data-constrained law for repeated data \citep{muennighoff2023scaling} predicts gains at every size we
train (\cref{sec:fit}).

\begin{figure*}[t]
  \centering
  \includegraphics[width=\linewidth]{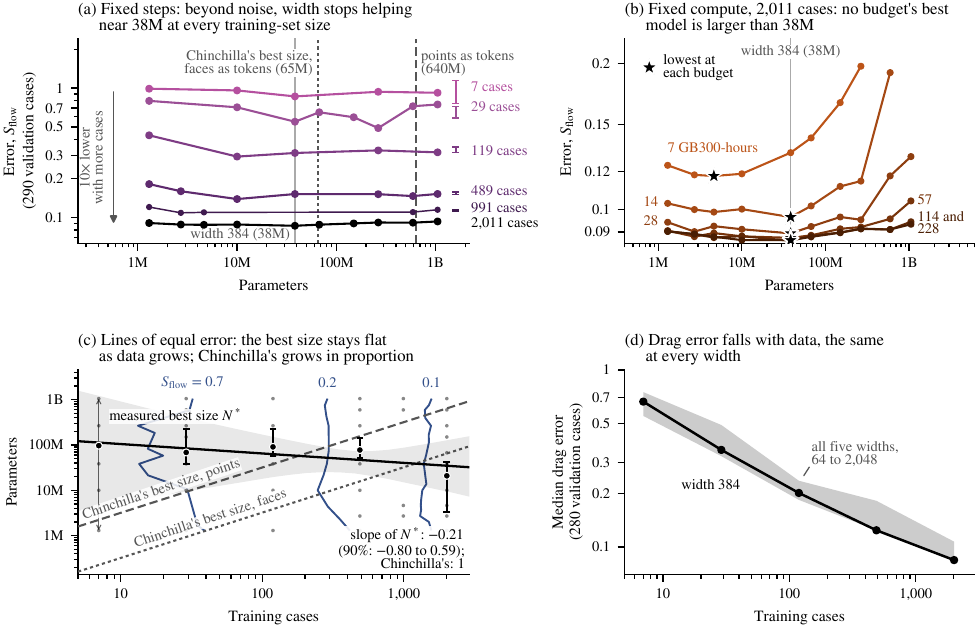}
  \caption{At 12 layers, width stops helping near 38M parameters at every training-set size, and the
    best size stays flat as data grows (c); more cases keep cutting the error (a, d). Bars: subset noise
    ($\pm1$ s.d.) in (a), $N^*$'s 90\% interval in (c); band in (c): the fit's 90\% interval.
    \gpuhours{}: hours of one GB300 GPU.}
  \label{fig:plateau}
\end{figure*}

\begin{figure}[t]
  \centering
  \includegraphics[width=\linewidth]{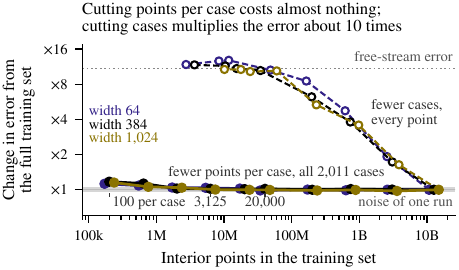}
  \caption{Interior points are not tokens. Change in $S_\mathrm{flow}$ from the full set at the same
    width, at 31,375 steps; widths offset in $x$.}
  \label{fig:points}
\end{figure}

We report five findings:
\begin{enumerate}[leftmargin=*,itemsep=1pt,topsep=2pt]
\item Width stops helping at 12 layers: the error $S_\mathrm{flow}$ (\cref{eq:sflow}; 1 for predicting the
undisturbed incoming flow, lower is better) stops improving beyond noise near 38M parameters at every
training-set size at fixed steps, and from 119 to 2,011 cases at fixed compute
(\cref{sec:size,fig:plateau}).
The slope of $\ln N^*$ in $\ln D$, for the measured best size $N^*$ and $D$ training cases, is $-0.21$
(90\% interval $-0.80$ to $0.59$), where both laws predict 1.
The plateau holds in six checks, a second architecture, 48 layers, and a second dataset among them
(\cref{sec:robust,sec:ensembles}).
\item Depth helps modestly, and ensembling is another scaling axis (\cref{sec:ensembles}): at width 384
and full data, 48 layers lower the error 7\% at fixed compute, and ensembling three seeds a further 7\%
at fixed steps.
\item The unit of data is the case (\cref{sec:points}): cutting each case to 20,000 interior points
costs nothing measurable, while removing the same number of points by dropping cases multiplies the
error about 10 times (\cref{fig:points}).
\item The error falls as a power law in cases, with no floor detected (\cref{sec:tests}): fitted on up
to 489 cases, the law predicts the error at four times the data within its 90\% intervals, and near
full data each doubling of the cases lowers the error about 20\%.
\item In an exploratory budget model with a closed-form optimum, solving takes most of the budget
until a dataset serves about 115 to 290 training runs (\cref{sec:budget}).
\end{enumerate}
\Cref{sec:conclusion} turns these findings into five rules.

\section{Related work}
\label{sec:related}

\paragraph{Scaling of CFD surrogates.}
AB-UPT is the closest prior work \citep{alkin2025abupt}.
Scaling one axis at a time on \drivaerml{}, it finds that more anchor tokens (the points it attends
over) help until 65k, three orders of magnitude fewer than a case's 150M interior points.
A wider model lowers the training loss, while the test loss levels off from width 384 and falls with
depth up to 60 layers and with more cases, much as we find.
On DrivAerNet++ \citep{elrefaie2024drivaernetpp}, more training, size, or points do not improve
AB-UPT's test error, and its authors suggest that noise from that dataset's lower-fidelity solver,
steady Reynolds-averaged Navier--Stokes (RANS), may cause this; we find the same plateau in size on
\drivaerml{}'s hybrid RANS--LES car cases.
In the \aerozoo{} paper \citep{sharpe2026aerozoo}, a Transolver \citep{wu2024transolver} on
\drivaerml{} changes its surface-pressure error by under 3\% from 20M to 354M parameters at 400
cases, and each doubling of cases lowers it about 12\%; our \drivaerml{} grid extends this to
\isla{}, 1.05B parameters, and four training-set sizes.
\citet{ashton2025fluid} project 7 to 56B parameters for a CFD foundation model on 0.3M to 1M
simulation cases, with exponents from operator learning \citep{herde2024poseidon} that imply
parameters growing as about the 1.8 power of the cases.
At fixed steps, we find a best size that grows at most as the 0.59 power (\cref{sec:size}).
Mesh surrogates for millions of points include UPT \citep{alkin2024upt}, Transolver, DoMINO \citep{ranade2025domino}, GeoTransolver
\citep{adams2025geotransolver}, \isla{}, and GLOBE \citep{sharpe2026globe},
benchmarked by AirfRANS \citep{bonnet2022airfrans} and CarBench \citep{elrefaie2025carbench}.
On the Well \citep{ohana2024well}, small models with strong priors compete with foundation models 100
to 1,000 times larger \citep{sankaran2026small}.
Pretrained PDE models beat training from scratch \citep{mccabe2023multiple}, by the most when
target samples are few, and larger ones gain more \citep{subramanian2023towards,herde2024poseidon,zhou2026crossdomain}; most
fine-tune for a fixed number of epochs or steps.
At each run's best checkpoint (neither fixed steps nor fixed compute), we find \aerozoo{}
pretraining worth 1.1 to 2.8 \drivaerml{} car cases at 6.
At 25 none is better beyond noise (two are worse), at 100 all seven fine-tunes are 10 to 22\% worse,
and size gives no gain (\cref{app:transfer}).
Other work links compute to graph-transformer size \citep{garnier2025training} and splits
data-generation compute across fidelities \citep{setinek2025multifidelity,setinek2026compute}.

\paragraph{Scaling laws.}
\citet{kaplan2020scaling} find that returns to model size diminish on fixed data, and that the data
needed to avoid this grow as the 0.74 power of the parameters; at fixed steps we find the same
plateau, but its onset stays near 38M parameters from 7 to 2,011 cases.
\citet{hoffmann2022training} fit loss as a floor plus power laws in parameters and tokens, so
compute-optimal training grows both together; a replication found the fit poor on the extracted data
and its intervals implausibly narrow \citep{besiroglu2024chinchilla}.
\citet{muennighoff2023scaling} find that under repeated data, extra epochs and parameters lose
value, while their law still grows the best size with the data; we find the same for epochs, but a
best size that stays flat as cases grow.
With weight decay up to about 30 times the usual, tuned with the learning rate and epochs at each
size, models on a fixed data budget keep gaining from parameters, and ensembles do better still
\citep{kim2025infinite}; we find that stronger decay alone gives no gain, while ensembles help
(\cref{sec:robust,sec:ensembles}).
\citet{bryant2026practical} add saturation and an overfitting term for the multi-epoch, data-limited
regime, and weather emulators have their own laws \citep{yu2026scaling,subramanian2026weather}.
\citet{alabdulmohsin2022revisiting} argue for evaluating a law by its extrapolation, which we do
with tests fixed in advance, as in pre-registered analyses \citep{nosek2018preregistration}.
\Cref{app:prior} sets our findings beside those of the works above that make a comparable claim.

\section{Method}
\label{sec:method}

\subsection{Data, model, and recipe}
\label{sec:data}

\paragraph{\aerozoo{}.}
We use \aerozoo{} v1.3 \citep{sharpe2026aerozoo}, whose samples are the time-averaged velocity and
pressure fields of unsteady Reynolds-averaged Navier--Stokes (URANS) runs with a laminar-to-turbulent transition model.
Each simulation case, a full PDE problem, places a body, or none in a duct, in one of eight enclosures
(flow setups, with their boundary conditions) at a Reynolds number from $10^3$ to about $10^8$.
The bodies come from seven geometry families: procedural blobs, streamlined bodies, bluff and
streamlined Blender shapes, cars, airframes, and CAD parts.
We use \aerozoo{}'s published splits, restricted to cases whose time mean has converged: 2,011
training, 290 validation, and 515 test cases, split by geometry.
A training case averages 6.3M interior points (cell centers; median 4.9M) and 2,127 CPU core-hours of simulation.

\paragraph{Nested subsets.}
The data axis $D$ counts distinct training cases, up to 2,011 at full data.
Each width has its own random order of the 2,011 cases, and its subset of size $D$ holds the first
$D$ cases of that order.
So one width's subsets are nested, and different widths see independent draws.
Independent draws keep one unlucky subset from biasing every width, at the cost of adding subset
noise, the scatter from which cases a subset happens to contain, to comparisons across widths.
The orders are not stratified by enclosure: a 7-case subset holds four or five of the eight.
The normalization constants are refit on each subset, as a user with $D$ cases would have them.

\paragraph{Model.}
\isla{} \citep{sharpe2026isla} takes the boundary meshes and the values prescribed on them as input.
Through attention over learned slices (soft clusters) of the boundary faces, it predicts fields (here
velocity and pressure) on the boundary faces and at any interior query point.
Interior points are read-only queries, so each point's prediction depends only on the point and the
boundary.
We use its \aerozoo{} configuration (12 layers, 128 slices) with three small changes
(\cref{app:model}), and vary only the width $w$ from 64 to 2,048: $N(w) \approx 248.9\,w^2 + 4{,}395\,w$
parameters, from 1.3M to 1.05B.
We scale width at 12 layers because a step's time grows slowly with width (as $N^{0.19}$ from width
384 to 1,024) and faster with depth (2.5 times from 12 to 48 layers; \cref{app:width});
\cref{sec:ensembles} tests depth.

\paragraph{Training.}
Each grid point trains one \emph{main run} of $\Smax = 125{,}500$ training steps $S$, four cases per
step, on a warmup-stable-decay schedule \citep{hu2024minicpm,hagele2024scaling} whose last 20\%
decays the learning rate to $10^{-6}$.
At full data $\Smax$ is about 250 epochs; at $D = 7$ it is 71,700.
\emph{Cooldown runs} branch off the main run and decay the learning rate over their own last 20\%,
ending at 31,375 and 62,750 steps, and also at 8,000 and 16,000 steps when $D \le 119$.
Each run ends in a final \emph{checkpoint}, and a grid point's \emph{best checkpoint} is the
lowest-error final checkpoint among its runs of at most $\Smax$ steps.
Muon \citep{jordan2024muon} updates the weight matrices and AdamW the rest, with weight decay
$10^{-4}$, and the peak learning rate falls with width (\cref{app:rate}).
Per case, each step draws 200,000 interior points and uses 200,000 boundary faces as input tokens, in
bfloat16.
We train without weight averaging, whose usual window of about 10,000 steps would lag the short
cooldown runs.

\paragraph{Scoring.}
Every checkpoint is scored on the 290 validation cases with \aerozoo{}'s scorer.
For a case, $\epsU$ and $\epsp$ are the volume-weighted root-mean-square errors of velocity and
pressure over the interior points, divided by the case's reference speed and dynamic pressure, and
$\varepsilon_{U}^{\mathrm{near}}$ and $\varepsilon_{p}^{\mathrm{near}}$ are the same errors within one
reference length of the body (\cref{app:scoring}).
Our error is \aerozoo{}'s primary interior metric, the composite flow score of its leaderboard,
\begin{equation}
  S_\mathrm{flow} = \Bigl(\prod_{k} \frac{\bar\varepsilon_k}{\bar\varepsilon_k^{\,\mathrm{fs}}}\Bigr)^{1/4},
  \quad k \in \{U,\ U^{\mathrm{near}},\ p,\ p^{\mathrm{near}}\},
  \label{eq:sflow}
\end{equation}
where $\bar\varepsilon_k$ is the mean of $\varepsilon_k$ over the split's cases (near-body errors over
cases with a body) and $\bar\varepsilon_k^{\,\mathrm{fs}}$ the same mean for predicting the
free stream (the undisturbed incoming flow) everywhere.
Such a prediction scores 1; lower is better.

\subsection{The runs}
\label{sec:runs}

A grid point is one $(w, D)$ pair, trained once.
The grid spans widths 64 to 2,048 and $D$ from 7 to 2,011 training cases, log-spaced, in three waves (dots in \cref{fig:plateau}c; \cref{fig:design} marks the waves).
The first two fill the $5\times5$ lattice of the five main widths, 64, 192, 384, 1,024, and 2,048
(1.3M, 10M, 38M, 265M, and 1.05B parameters), and
the five main training-set sizes $D \in \{7, 29, 119, 489, 2011\}$.
The third adds 15 grid points off the lattice, placed where the fit to the first two waves was least
certain (\cref{app:rulea}), and continues the three full-data main runs at widths 384, 1,024, and
2,048 to 251,000 steps.
In all, the grid has 43 runs: 40 grid points and the three continued main runs.

\subsection{Hypotheses, fit, and comparisons}
\label{sec:fit}

\paragraph{Hypotheses.}\looseness=-1
Chinchilla's rule and its extension to repeated data both predict that the best model size grows in
proportion to the data.
Chinchilla's compute-optimal size for $U_D$ unique tokens is $U_N = 0.051\,U_D$, so for a fixed count of tokens per case, $U_N$ is proportional to the training cases $D$.
The rule assumes one pass over the data, while our runs see each case 250 to 71,700 times.
The data-constrained law of \citet{muennighoff2023scaling} covers many epochs by discounting parameters
beyond $U_N$, so that their effective count levels off at 6.3 times $U_N$ (\cref{app:compute}).
With interior points as tokens, $U_N$ is 640M at 2,011 cases, and the law predicts gains at every size
we train; with boundary faces as tokens, $U_N$ is 65M, and the effective count levels off near 410M.
Every main run takes 125,500 steps, so the tokens processed do not change with the data.
The test is whether the measured best size $N^*$, the vertex of a quadratic in $\ln N$ fitted to the
widths' errors at one $D$, grows in proportion to $D$: a slope of 1 for $\ln N^*$ in $\ln D$, or
0 for a fixed size.

\paragraph{The fitted law.}
We fit forms of a scaling law to $S_\mathrm{flow}$, $L = E + A_N N^{-\alpha} + A_D D^{-\beta}$, with or
without an overfitting term $A_O N^{\mu} D^{-\nu}$ and a steps term $A_S S^{-\sigma}$.
$E$ is the error that no axis removes, and only the forms with the overfitting term have a best
size $N^*(D)$ at fixed $D$.
We fit $\ln L$ by a Huber loss with L-BFGS-B, as in \citet{besiroglu2024chinchilla}, and choose the
form by how well it predicts each training-set size held out in turn.
A parametric bootstrap of 2,000 draws, with per-run, subset, and per-checkpoint noise, gives 90\%
intervals (\cref{app:noise}).
The \emph{final} fit uses all 43 runs of the grid; \cref{sec:tests} tests the law on runs its fit
never saw.

\paragraph{Comparing runs.}
\label{sec:compare}
A comparison at \emph{fixed steps} gives two runs the same number of training steps; the plateau
plots (\cref{fig:plateau}a, c) give every grid point the same step budget, $\Smax$, and take its best
checkpoint within it.
One at \emph{fixed compute} gives them the same training cost in \gpuhours{} (one GPU for one hour),
so a wider model trains for fewer steps; each width is read at the steps a budget buys
(\cref{app:compute}).
A comparison of two runs, or of two sets of seeds, takes the ratio of their errors and calls it
\emph{better}, \emph{worse}, or \emph{within noise} by whether it lies outside a two-sided 90\%
band of that ratio (depth and ensemble comparisons use 95\%).
A band comes from seeds where they exist (the \emph{seed band}), else from the fit's
noise model (\cref{app:noise,app:bands}).

\section{Results}
\label{sec:results}

\subsection{Width stops helping at 12 layers}
\label{sec:size}

\looseness=-1
At 12 layers and fixed steps, the error stops falling by width 384 (38M parameters) at every
training-set size from 7 to 2,011 cases, within noise (\cref{fig:plateau}a).
At full data, all ten widths, from 1.3M to 1.05B parameters, lie within 8.0\% of one another,
and widths 96 to 768 lie within 4.3\% of the best.
At each of the five lattice sizes, width 192 or 384 (10M or 38M parameters) has the lowest error or
is within noise of it.
Below full data, no width above 384 beats the best width at or below 384 by more than the subset
noise, which at $D \le 119$ is as large as most width effects.
More data keep helping, with diminishing returns: from 489 to 2,011 cases, width 384's error falls
43\% at fixed steps.

The fixed-compute view agrees (\cref{fig:plateau}b), since steps help little at full data: four
times the steps lower the error by at most 5\% (\cref{fig:curves}).
At 2,011 cases, width 384 is lowest at every budget from 14 to 228 \gpuhours{}, with widths 96 to 192
within noise of it; only at 7 \gpuhours{}, which buy at most 7,700 steps, is width 128 (4.6M
parameters) lowest.
Where all ten widths are present, width 2,048's excess over width 384 falls from 44\% at 28
\gpuhours{} to 7.8\% at 228, close to its 8.0\% at fixed steps.
No width above 384 lies on the compute-optimal frontier at 119, 489, or 2,011 cases.
Read as isoFLOP profiles \citep{hoffmann2022training}, each budget's curve has its fitted vertex near
20M from 14 to 228 \gpuhours{}, where the data-constrained law predicts 280M to 1.8B
(\cref{app:compute}).

\Cref{fig:plateau}c shows how the measured best size $N^*$ moves with data.
Chinchilla's $U_N$ grows from 2.2M at 7 cases to 640M at 2,011 (\cref{sec:fit}).
The best-size vertex (\cref{sec:fit}), fitted at each of the five lattice sizes, stays between 21M
and 97M and is 21M at full data (90\% interval 3.3M to 43M), below Chinchilla's 65M and 640M.
Its least-squares slope in $\ln D$ is $-0.21$ (90\% interval $-0.80$ to $0.59$, with subset noise),
where both laws predict 1; 0.04\% of bootstrap draws reach 1, and neither epochs nor
checkpoints drive the slope (\cref{tab:nstar}).
Without the 7-case point, where every width scores near the free stream, the slope is $-0.15$ ($-0.56$
to $0.05$) at tuned rates (\cref{app:lowrate}).

\paragraph{Drag.}
Width does not lower the drag error either.
The drag error $\varepsilon_{C_F}$ is the relative error of the predicted drag, the force on the body
along the incoming flow (the fastest inlet's if several), on the 280
validation cases with a body.
At 2,011 cases the five lattice widths span 0.084 to 0.107 (\cref{fig:plateau}d), and at fixed
steps the median falls with data at every width, as $D^{-0.31}$ from 489 to 2,011 cases (90\%
interval $-0.37$ to $-0.25$; $S_\mathrm{flow}$: $D^{-0.39}$, $-0.46$ to $-0.32$).
Whole-force, cross-flow (lift and side force), surface-pressure, and wall-shear errors behave alike
(\cref{app:engmetrics}).

\subsection{The plateau holds across tuning, seeds, and data}
\label{sec:robust}

\begin{figure*}[t]
  \centering
  \includegraphics[width=\linewidth]{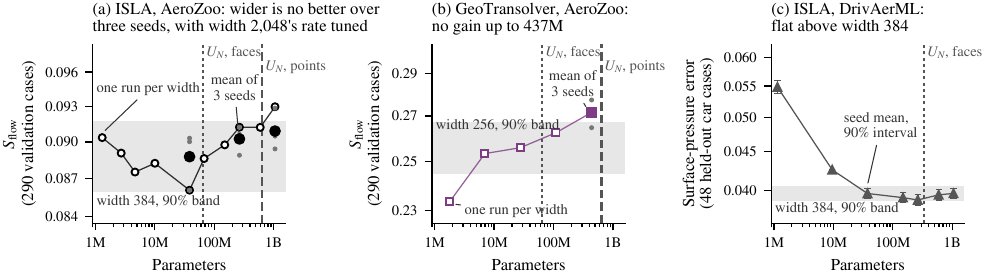}
  \caption{The width plateau holds with three seeds and width 2,048's rate tuned (a), for a second
    architecture (b), and on a second dataset (c). Full data, final checkpoints in (a) and (b), each
    panel in its own metric; $U_N$: Chinchilla's predicted best size; bands: \cref{app:bands}.}
  \label{fig:robust}
\end{figure*}

Tuned rates, more seeds, stronger weight decay, a second architecture, and a second dataset each leave
the plateau in place.
At fixed steps (125,500), over three seeds each, width 2,048 at its best learning rate is 2.4\% worse
than width 384 (90\% interval $-0.9$ to $+5.8\%$; \cref{fig:robust}a), and width 1,024 is 1.7\% worse
($-1.6$ to $+5.0\%$), both within noise.
A learning-rate sweep at full data bracketed width 2,048's best rate, $2.8\times10^{-4}$, and put
width 384's at or above the grid's $1.125\times10^{-3}$ (\cref{fig:seeds}).
Below full data the best rate rises as the data shrink, up to 16 times the grid's, and the error
falls by up to 30\%, while the best size still does not grow with data (\cref{tab:lowrate}).
Stronger weight decay does not help at full data: at widths 384 and 2,048, no decay tried (up to 0.4,
4,000 times the default) beats the default $10^{-4}$ beyond noise on validation cases, at 2,011 cases
or at 489 (one seed, 31,375 steps; \cref{tab:wd}).

\paragraph{A second architecture.}\looseness=-1
GeoTransolver \citep{adams2025geotransolver} pools the interior points it predicts into its learned
slices, while \isla{} builds them from the boundary faces.
Swept from 1.8M to 437M parameters at 2,011 cases, at its default learning rate, it gains nothing from
size: its error rises with size from width 64, the smallest (\cref{fig:robust}b).
At fixed steps, the largest model's three seeds average 6.2\% worse than one run of width 256, the
reference width (28M; 90\% interval $+1.6$ to $+11.0\%$; \cref{app:geo}).

\paragraph{A second dataset.}
\drivaerml{} \citep{ashton2024drivaerml} holds one family of car cases, time-averaged hybrid RANS--LES
(large-eddy simulation) solutions with a median of 16.9M boundary faces each.
\isla{}, trained to predict surface fields only, ran at 1.1M to 1.05B parameters and 6 to 400
training car cases, scored by the geometric mean of the surface-pressure error over 48 held-out cars.
Counting boundary faces as tokens, Chinchilla's rule predicts a best size of 340M at 400 cases.
At each width's best checkpoint, every width from 384 to 2,048 is within noise of width 384 (band
2.2\%; \cref{fig:robust}c): width 1,024, with 263M parameters, is lowest by 2.0\%, so this flat range
cannot place the best size below Chinchilla's.
Widths 192 and 64 are 7.5\% and 38\% worse.
The slope of the measured best size in $\ln D$ is $-0.07$ (90\% interval $-0.21$ to $+0.84$), which
rules out Chinchilla's slope of 1 but not 0.5 (\cref{app:drs}).

\subsection{Depth and ensembling}
\label{sec:ensembles}

\begin{figure}[t]
  \centering
  \includegraphics[width=\linewidth]{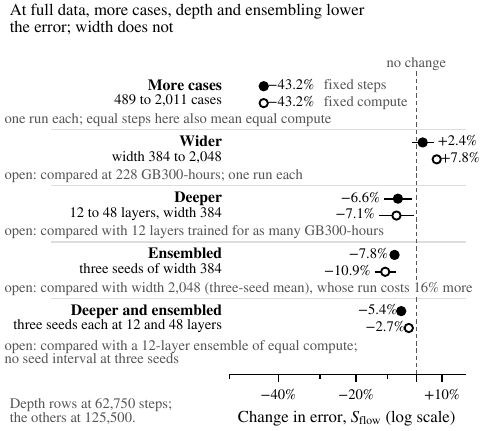}
  \caption{Filled: fixed steps; open: equal or lower compute; bars: 95\% intervals where seeds
    allow.}
  \label{fig:levers}
\end{figure}

Depth lowers the error where width does not (\cref{fig:levers}).
At full data and 62,750 steps, three seeds of width 384 at 48 layers (152M parameters) score 6.6\%
below eight 12-layer seeds of that width at fixed steps (95\% interval $-11.3$ to $-1.7\%$).
At fixed compute they score 7.1\% below width 384 at 12 layers trained for as many \gpuhours{}
($-13.0$ to $-0.8\%$).
At 489 cases, with each model at its best rate, 48 layers are 9.0\% lower at fixed steps,
and the gain does not grow detectably from 119 to 2,011 cases (\cref{app:depth}).
Below full data, at the grid's rate, the deep model is 2 to 11\% worse than the best 12-layer run its
compute buys.
Once the model is deep, its parameter count matters little: at 48 layers, widths 96 to 768 (11M to
595M parameters) tie width 384 at 489 and 2,011 cases, at fixed steps and fixed compute
(\cref{app:width48}), and 96 layers are within noise of 48.

Ensembling $K$ seeds, averaging their predicted fields, lowers the error further.
Over every $K$ of eight width-384 seeds at full data and fixed steps, the gain is 5.7\% at $K = 2$, 7.8\% at 3, 10.4\% at 8, and 12.1\% as $K$ grows without bound
(10.7 to 13.5\%; \cref{app:ensembles}).
The gain grows with data: at fixed steps, two seeds gain 2.7\% at 119 cases, 3.4\% at 489, and 5.7\%
at 2,011.
Ensembles also beat width for less compute: three width-384 models, each at 125,500 steps,
take 0.86 times the training compute of one width-2,048 run and are 10.9\% better than width 2,048's three seeds at its tuned rate
(95\% interval 7.3 to 14.3\%).
Ensembling stacks with depth: at 62,750 steps, an ensemble of three 48-layer seeds scores 0.0762, 7.0\% below
their mean, 5.4\% below a three-seed 12-layer ensemble at fixed steps, and 2.7\% below a 12-layer
ensemble of equal compute.
In the three-seed ensembles of \cref{sec:robust}, ensembling cuts the training-case error by 19 to 20\% and the validation error by
5.3 to 7.2\% (widths 384 to 2,048), so most validation error is common to all seeds.

\subsection{The case is the unit of data}
\label{sec:points}

Wider models fit their training cases more closely without generalizing better.
At full data and fixed steps, the three-seed geometric mean of $S_\mathrm{flow}$ on 290 of the
training cases is 0.033 at width 384, 0.024 at 1,024, and 0.022 at 2,048, or 0.37, 0.27, and 0.24
times the validation error.
Their validation errors stay within 0.086 to 0.093.

In \isla{}, interior points are read-only queries (\cref{sec:data}), so cutting them removes
supervision only.
The points experiment trains widths 64, 384, and 1,024 on all 2,011 cases for 31,375 steps, with each case's interior
cut to a fixed random subset of points and every boundary face, a mean of 630,000 per case, kept as
input and target.
Its statistic is the token share $r$: the rise in ln error from cutting points within each case,
divided by the rise from cutting as many points by dropping whole cases, pooled over widths.
So $r = 0$ if cutting points costs nothing and $r = 1$ if it costs as much as cutting cases; a cut
level is case-like if $r$'s 90\% interval lies below $1/3$, and token-like if above $2/3$.

Every cut level is case-like (\cref{fig:points}).
The main experiment cuts each case to 1.52M, 370,000, 100,000, and 20,000 interior points, the last
310 times fewer than the average case holds.
The pooled $r$ ranges from $-0.009$ to $0.000$, every interval lies inside $-0.06$ to $0.04$, and all
12 per-width values are case-like.
$S_\mathrm{flow}$ moves by at most 2.4\% down to 20,000 interior points per case.
Dropping cases instead, to the 7 cases that hold as many points, multiplies the error by 10.4 to 10.6,
to about the free-stream error, where it stays down to one case.
With points cut further, $S_\mathrm{flow}$ stays within noise down to 3,125 points per case ($+2.0\%$, within the
$\pm2.7\%$ band for the three widths' mean), then rises by 3.6\% at 1,000, 9.1\% at 320, and 14.9\%
at 100.
High-Reynolds-number cases and the near-body errors lose no more (\cref{app:resolution}).
Without boundary-face targets (widths 64 and 384), every matched cut is still case-like (pooled $r$
0.000 to $+0.018$; \cref{app:points}).
Every target still comes from a fine-mesh solution, and each cut is a fixed random subset of its
points, so the storage resolution (interior points stored per case) can be far below the
simulation resolution (the mesh's cell count); \cref{sec:budget} separates the two.

On \drivaerml{}'s volume fields, interior points are not tokens for \isla{} either.
There \isla{} predicts the interior fields of 400 training car cases, a median of 158M interior points
each, with no boundary-face targets, scored on volume pressure (\cref{app:drsv}).
Cutting each case to 40M, 9.8M, or 2.4M interior points, as many points as dropping to 100, 25, or 6
cars, costs less than a third as much as dropping cars at every level and width.
Dropping to 6 cars multiplies the error by 3.5.
The error stays within noise down to 100,000 points per case, 1,600 times fewer than a median case
holds, and rises beyond noise at 20,000.

Chinchilla's rule fails here because the two kinds of data differ.
A language model sees each token about once, and each token adds new information.
For \isla{}, a case's millions of interior points are largely redundant, while each new case, a new PDE
problem with its own geometry, boundary conditions, and Reynolds number, lowers the error.

\subsection{A scaling law in cases}
\label{sec:tests}

Across the grid, the error falls as a power law in cases, while width and steps change it little
(\cref{sec:size}), and the fitted law of \cref{sec:fit} agrees.
Holding out each training-set size in turn selects its form without an overfitting term.
With a steps term added so that every checkpoint counts, the final fit's size term is flat above
about 3M parameters, with the size exponent $\alpha$ at its bound of 3, and its data exponent $\beta$
is 0.44 (0.35 to 0.53) over 7 to 2,011 cases.
Its floor $E$ is zero on the validation split and 0.017 ($-0.009$ to $0.043$) on the test split,
where a refit keeps $\beta$ (0.49) and $\alpha$ inside their validation intervals
(\cref{app:testsplit}), so no floor is detected within 2,011 cases.

Fitted only on runs with $D \le 489$, the law predicts the five lattice widths at 2,011 cases, four
times the data, within its 90\% intervals (about $-15$ to $+20\%$) and with a typical error of 13\%;
a separate power law in $D$ for each width does no better (15\%).
\Cref{app:law} gives this test beside two others, of steps and of interpolation, both on
$S_\mathrm{flow}$ and per field.

The slope flattens near full data.
At widths 64, 96, 1,536, and 2,048 and 125,500 steps, the local data exponent is 0.50 (0.37 to 0.64
between widths) from 489 to 991 cases and 0.32 (0.25 to 0.39) from 991 to 2,011.
The law's single $\beta$ of 0.44 averages over this bend and overstates the gain near full data, so
\cref{sec:budget} plans with the local 0.32: about 20\% lower error per doubling of cases.
On the lattice widths, tuned rates shrink the bend between 119--489 and 489--2,011 cases from 0.17 to
about 0.1, so the untuned 0.32 may be a few hundredths high (\cref{app:lowrate}).

\section{Spending a fixed budget}
\label{sec:budget}

How should a budget be split between solving simulation cases and training a surrogate on them, and
how fine should the meshes be?
We solve it in general, then calibrate it on \isla{} and \aerozoo{} (\cref{app:budget}).

\paragraph{The problem.}
We choose three numbers: the training cases $D$; the simulation resolution $M$, mesh cells per case,
which sets the solving cost and the targets' discretization error; and the storage resolution
$P_s \le M$, interior points stored per case.
We fix the model at width 384 and 12 layers (\cref{sec:size}), its epochs, and the
$P_\mathrm{train} = 20{,}000$ interior points that training reads per case (\cref{sec:points});
a 48-layer model changes only the cost of training.
In $S_\mathrm{flow}$, the surrogate's error relative to its simulated targets falls with the
training cases, and the targets' error relative to the mesh-converged solution falls with the mesh:
\begin{equation}
  \varepsilon_{\mathrm{surr}} = \varepsilon_{s} \Bigl(\frac{D}{D_\mathrm{ref}}\Bigr)^{-\eta}, \quad
  \varepsilon_{\mathrm{disc}} = \varepsilon_{d} \Bigl(\frac{M}{M_0}\Bigr)^{-q},
  \label{eq:budget-errors}
\end{equation}
where $\varepsilon_{s}$ is the surrogate's error with $D_\mathrm{ref}$ training cases, $\eta$ its
data slope, $\varepsilon_{d}$ the discretization error on a calibration mesh of $M_0$ cells, and
$q = p_\mathrm{conv}/3$ for a solver whose error falls as the cell size to the power
$p_\mathrm{conv}$ (the cell size scales as $M^{-1/3}$ in 3D).
We minimize one model's total error $\varepsilon_{\mathrm{tot}}$, with
$\varepsilon_{\mathrm{tot}}^2 = \varepsilon_{\mathrm{surr}}^2 + \varepsilon_{\mathrm{disc}}^2$.
A budget of $B$ dollars buys $D = B/C(M)$ training cases, at a cost per training case of
\begin{equation*}
  C = (1 + h)\,c_s (M/M_0)^{\gamma} + R\,c_t + c_{st},
\end{equation*}
where $c_s$ is the cost to solve one case on the calibration mesh, $\gamma$ the exponent of solving
cost in $M$, $h$ the held-out cases solved per training case, and $c_t$ the cost of one training run
per training case, all in dollars.
$R$ counts the full training runs made on the dataset over its life: 1 for a one-shot engineering
dataset, 20 (our default) for a generation of models, and 400 for heavy reuse.
Storage, $c_{st}$, grows with $P_s$, while the error stops changing above $P_\mathrm{train}$, so the
optimum stores what training reads, $P_s = P_\mathrm{train}$, and stores held-out cases, scored on
every point, in full (\cref{app:budget-derivation}).

\paragraph{The optimum.}
With $D = B/C(M)$, one variable is free.
At the budget optimum, marked ``opt'', a last dollar lowers the error equally through more cases or a
finer mesh, so $d\varepsilon_{\mathrm{tot}}/d\ln M = 0$ (\cref{app:budget-derivation}).

\smallskip
\noindent\colorbox{black!6}{\begin{minipage}{\dimexpr\columnwidth-2\fboxsep\relax}
  With the effective cost exponent $\gamma_\mathrm{eff} = d\ln C/d\ln M$ of a training case, the
  optimum balances the two errors:
  \begin{equation}
    \frac{\varepsilon_{\mathrm{disc}}^2}{\varepsilon_{\mathrm{surr}}^2} = \frac{\eta\,\gamma_\mathrm{eff}}{q}.
    \label{eq:budget-condition}
  \end{equation}
  Neglecting training and storage ($\gamma_\mathrm{eff} = \gamma$),
  \begin{equation*}
      M_\mathrm{opt} = M_0 \Bigl[\frac{q}{\eta\gamma}
        \Bigl(\frac{\varepsilon_{d}}{\varepsilon_{s}}\Bigr)^{2}\Bigr]^{\frac{1}{2(q + \eta\gamma)}}
        \Bigl(\frac{B}{(1 + h)\,c_s D_\mathrm{ref}}\Bigr)^{\frac{\eta}{q + \eta\gamma}},
  \end{equation*}
  so the mesh grows as $B^{\eta/(q + \eta\gamma)}$ and the cases as $B^{q/(q + \eta\gamma)}$, and
  $\varepsilon_{\mathrm{tot}}^2 = \varepsilon_{\mathrm{surr}}^2\,(1 + \eta\gamma/q)$.
  Then take $D_\mathrm{opt} = B/C(M_\mathrm{opt})$.
  Training's share of the budget is $f_\mathrm{train} = R\,c_t/C(M_\mathrm{opt})$, so solving costs
  more than training while $R\,c_t < (1 + h)\,c_s (M_\mathrm{opt}/M_0)^{\gamma}$.
\end{minipage}}
\smallskip

\begin{figure}[t]
  \centering
  \includegraphics[width=\linewidth]{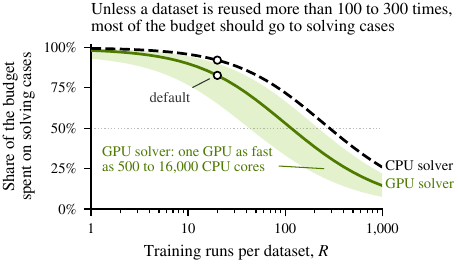}
  \caption{Share of a \$10M budget spent on solving (budget model at 12 layers, \cref{app:budget}).
    The GPU line assumes one GB300 GPU solves as fast as 2,000 CPU cores; the band, 500 to 16,000.}
  \label{fig:runs}
\end{figure}

\paragraph{In practice.}
We calibrate on \aerozoo{} (\cref{tab:budget-inputs}) with $\eta = 0.32$, the data slope from 991 to
2,011 cases (\cref{sec:tests}).
The optimum then depends most on the order of convergence,
$p_\mathrm{conv} = 1$ (0.5 to 2), and on the cost of solving a case, $c_s = \$72$ on CPUs, 158 times
the $c_t = \$0.46$ of training on it once (\cref{tab:budget-sens}).
On one GPU, published GPU solvers run as fast as 500 to 16,000 CPU cores (\cref{tab:budget-prices});
we assume one GB300 matches 2,000 CPU cores.
\Cref{tab:budget-ten} gives the full budget model's optimum at \$10M for each solver, and
\cref{fig:runs} shows how it moves with $R$.
\begin{table}[t]
  \centering
  \caption{The \$10M optimum of the full budget model at 12 layers.}
  \label{tab:budget-ten}
  \small
  \setlength{\tabcolsep}{4pt}
  \begin{tabular}{@{}lrr@{}}
    \toprule
    & CPU solver & GPU solver \\
    \midrule
    Cost to solve a case, $c_s$ & \$72 & \$10.1 \\
    Training cases, $D_\mathrm{opt}$ & 84,400 & 182,000 \\
    Mesh cells per case, $M_\mathrm{opt}$ & 6.6M & 15.5M \\
    Solving, training at $R = 20$ & 92\%, 7.7\% & 83\%, 17\% \\
    $R$ at which solving is half the budget & 290 & 115 \\
    \quad the same at 48 layers & 115 & 46 \\
    Training at $R = 400$ & 57\% & 74\% \\
    Error at $R = 400$, over $R = 20$ & $+17\%$ & $+31\%$ \\
    \bottomrule
  \end{tabular}
\end{table}
The box's closed form gives the full model's $M_\mathrm{opt}$ within 2\% at $R = 20$ and 18 to 25\%
low at 400, and its $D_\mathrm{opt}$ within 2\% at $R = 20$ and 9 to 11\%
high at 400.
A 48-layer model at width 384 costs 2.5 times as much per step, so $c_t$ grows 2.5 times:
\cref{fig:runs}'s curves shift 2.5 times left, and training's share at $R = 20$ rises to 17\%
on CPUs and 32\% on GPUs.

\section{Conclusion}
\label{sec:conclusion}
\label{sec:discussion}

For \isla{} on data like \aerozoo{}, we recommend training width 192 to 384 at 48 layers and
ensembling a few seeds, where training compute allows.
The rest of the budget should go to solving many more cases: at \$10M and 20 training runs per
dataset, the 12-layer budget model buys 84,400 to 182,000 cases (\cref{tab:budget-ten}).
The rules behind it:
\begin{enumerate}[leftmargin=*,itemsep=0pt,topsep=1pt,parsep=0pt]
\item Stop widening at about 38M parameters: at 12 layers and fixed steps, no wider model is better
beyond noise at any size from 7 to 2,011 cases (\cref{sec:size}).
\item Deepen, then ensemble: at full data and 62,750 steps, 48 layers at width 384 score 7.1\% below
12 layers at fixed compute (three seeds), and ensembling the three cuts a further 7.0\% at fixed
steps (\cref{sec:ensembles}).
\item Count data in cases: at fixed steps (31,375), with every boundary face kept, 20,000 interior
points per case cost nothing measurable (\cref{sec:points}).
\item Expect about 20\% lower $S_\mathrm{flow}$ per doubling of cases: the data slope near full data is 0.32
at fixed steps (\cref{sec:tests}).
\item Spend most of the budget on solving: in the budget model, solving takes more than half until
a dataset serves about 290 (CPU solver) or 115 (GPU solver) training runs, and 115 or 46 at 48 layers (\cref{sec:budget}).
\end{enumerate}

\paragraph{Limitations.}\looseness=-1
The best-size slope's upper bound, 0.59, leaves room for growth beyond 2,011 cases
(\cref{sec:size}).
Both architectures attend over learned slices; a slice-free model such as AB-UPT is future work.
Depth was tested to 96 layers at full data and to 48 below it (\cref{app:depth}).
The budget model's optima, 31,000 to 227,000 training cases for $R$ from 1 to 400, lie 16 to 113
times beyond the 2,011 measured, so its data slope is extrapolated (\cref{tab:budget-runs}).

\ificmlshowauthors
\section*{Acknowledgments}
We thank Corey Adams for suggesting the analogy behind the title.
\fi

\section*{Impact statement}
This work measures how to spend compute and simulation cases when training neural surrogates for
aerodynamics.
Its main practical consequence is that, for this kind of data, the model need not grow with the data,
which lowers the energy and hardware needed to train it; the cost moves to generating simulation cases.
\aerozoo{}'s cases took 2,100 CPU core-hours on average, but generating cases increasingly runs on
GPUs, and our central estimate for a GPU solver is about 1.4 \gpuhours{} per usable \aerozoo{} case (\cref{app:budget-costs}).
We see no direct ethical risk beyond those of faster aerodynamic design in general.

\section*{AI disclosure statement}
We used large language model (LLM) coding agents throughout this work, with the authors closely
involved at every step.
The authors chose the research questions, approved each design and each change of scope, and decided
how to interpret and present the results.
Under their direction, the agents drafted experimental designs, implemented the training-recipe changes
and the scoring and analysis code, ran and monitored the cluster jobs, produced the figures and tables,
searched the literature, and drafted the manuscript.
The authors carefully read and edited the full paper and take full responsibility for its content.
No generative AI produced the simulation data, the training targets, or the trained surrogates, and
none is part of the methodology.

\bibliography{refs}
\bibliographystyle{icml2026}

\newpage
\appendix
\onecolumn
\section{Our findings beside prior work}
\label{app:prior}

\newcolumntype{P}[1]{>{\raggedright\arraybackslash}p{#1}}
\begin{table}[!h]
  \caption{Our findings beside prior work on neural PDE and CFD surrogates, from agreement to difference.}
  \label{tab:prior}
  \centering
  \footnotesize
  \setlength{\tabcolsep}{5pt}
  \begin{tabular}{@{}P{6.3cm}P{5.6cm}P{4.5cm}@{}}
    \toprule
    Prior work finds & We find & Likely reasons for a difference \\
    \midrule
    \citet{alkin2025abupt}, on \drivaerml{} (\emph{agrees}): more anchor tokens help until 65k, and a
      model with 131k shows signs of overfitting. The test loss levels off from width 384 (at depth
      12), and falls with depth to 60 layers and with more cases.
      & Cutting each case to 20,000 interior points costs at most 2.4\% at fixed steps. On
        \drivaerml{}, widths 384 to 2,048 tie. On \aerozoo{}, 48 layers beat 12 by 7 to 9\% at fixed
        steps, and more cases help.
      & None needed. \\
    \addlinespace[1.5pt]
    \citet{sankaran2026small} (\emph{agrees}): on the Well, models of 1M to 10M parameters with strong
      priors compete with foundation models 100 to 1,000 times larger, and at 10M parameters joint
      training across PDE families dilutes each task.
      & Width stops helping near 38M parameters, and \aerozoo{} pretraining helps only with few target
        cases.
      & None needed. \\
    \addlinespace[1.5pt]
    \citet{alkin2025abupt}, on DrivAerNet++ (\emph{mostly agrees}): more steps, size, or points do
      not improve the test error, and noise from the dataset's lower-fidelity solver may cause this.
      & On \aerozoo{}, steps, width, and points help little, while more cases still help (43\% lower error from
        489 to 2,011 cases at fixed steps). The size plateau also holds on \drivaerml{}'s hybrid
        RANS--LES car cases.
      & They held the cases fixed. A plateau in size need not come from solver noise. \\
    \addlinespace[1.5pt]
    \citet{subramanian2023towards,mccabe2023multiple,herde2024poseidon} (\emph{mixed}):
      pretraining beats training from scratch, by the most with few target samples, and larger models
      gain more where tested.
      & \aerozoo{} pretraining is worth 1.1 to 2.8 \drivaerml{} car cases at 6, none at 25, and is 10
        to 22\% worse at 100. Larger models are no better (\cref{app:transfer}).
      & Their fine-tunes run a fixed 200 to 500 epochs, few steps on a small target set; ours run
        16,000 steps (three, 62,750). Our target's cars are morphs of one shape. \\
    \addlinespace[1.5pt]
    \citet{zhou2026crossdomain} (\emph{mostly differs}): pretraining on six 3D CFD datasets cuts the error 2
      to 3 times at the same number of target cases, in fine-tunes of a fixed 400 or 4,000 steps,
      more so with larger models and more diverse data.
      & As above, from one pretraining dataset.
      & From scratch, their models get 400 or 4,000 steps; ours keep their best checkpoint, up to
        step 62,750. They pool six datasets, \drivaerml{} among them. \\
    \addlinespace[1.5pt]
    \citet{ashton2025fluid} (\emph{differs}): a CFD foundation model would need 7 to 56B parameters
      for 0.3M to 1M cases, with exponents from operator learning \citep{herde2024poseidon} that imply
      parameters growing as about the 1.8 power of the cases.
      & At fixed steps the best size grows at most as the 0.59 power of the cases (90\% bound). At
        fixed compute the fitted isoFLOP vertex stays near 20M from 14 to 228 \gpuhours{}.
      & Their exponents come from 2D operator learning. Our 2,011 cases are 150 to 500 times fewer
        than their projections assume. \\
    \bottomrule
  \end{tabular}
\end{table}

\begin{table}[!h]
  \caption{Our findings beside scaling laws fitted mostly on language models; a difference here sets physics beside language.}
  \label{tab:prior-lm}
  \centering
  \footnotesize
  \setlength{\tabcolsep}{5pt}
  \begin{tabular}{@{}P{6.3cm}P{5.6cm}P{4.5cm}@{}}
    \toprule
    Prior work finds & We find & Likely reasons for a difference \\
    \midrule
    \citet{kaplan2020scaling} (\emph{mixed}): returns to size diminish on fixed data; the data
      needed to avoid this grow as the 0.74 power of the parameters, so the plateau's onset grows with data.
      & The same plateau, but its onset stays near 38M parameters from 7 to 2,011 cases at fixed
        steps.
      & Their loss depends weakly on shape; in \isla{}, depth helps where width stops,
        and a case's points are largely redundant (\cref{sec:points}). \\
    \addlinespace[1.5pt]
    \citet{muennighoff2023scaling} (\emph{mixed}): on repeated data, epochs and extra parameters
      lose value; effective parameters saturate at 6.3 times the optimal size,
      which grows with unique data.
      & Epochs lose value too: four times the steps gain at most 5\%. The best size stays
        flat at fixed steps, and isoFLOP vertices sit near 20M, where the law predicts 280M to 1.8B.
      & As for \citet{kaplan2020scaling}. \\
    \addlinespace[1.5pt]
    \citet{kim2025infinite} (\emph{mixed}): on fixed data, weight decay up to about 30 times
      the usual 0.1, tuned with rate and epochs per size, restores size gains.
      Ensembles do better still.
      & Decay alone, up to 0.4 at a fixed rate and step count, gives no gain; the strongest raise the
        training-case error 71\% and 275\%. Ensembles help (\cref{sec:ensembles}).
      & They tune decay jointly with the rate and epochs; we vary it alone. Strong decay limits
        \isla{}'s fit without helping it generalize. \\
    \addlinespace[1.5pt]
    \citet{bryant2026practical} (\emph{mixed}): across vision, scientific ML, and language, they fit
      multi-epoch, data-limited runs with a saturating law whose
      overfitting term grows with size and shrinks with unique data.
      & The error levels off with size (at its tuned rate, width 2,048 ties 384). Held-out sizes select
        the simpler form without that term, within 10\% of the best; the term improves that error
        2.5\%.
      & More width fits training cases more closely, while at tuned rates the error on unseen cases
        rises no more than noise (\cref{sec:points,sec:robust}). \\
    \addlinespace[1.5pt]
    \citet{hoffmann2022training} (\emph{differs}): at fixed compute, grow the model with the data, at
      about 20 tokens per parameter, each token seen about once.
      & At fixed steps the best size stays flat as cases grow: slope $-0.21$ (90\%: $-0.80$ to $0.59$)
        where the rule predicts 1. IsoFLOP vertices stay near 20M from 14 to 228 \gpuhours{}.
      & Each case is seen 250 to 71,700 times, so more compute buys repeats. Below width 512, a step
        costs about the same at every width. \\
    \bottomrule
  \end{tabular}
\end{table}
\FloatBarrier

\section{Method details}
\label{app:results}\label{app:protocol}

\subsection{Model, training, and scoring}
\label{app:model}
\begin{itemize}[leftmargin=*,itemsep=1pt,topsep=2pt]
  \item The model is \isla{} as first released \citep{sharpe2026isla}, with three changes to its
    published configuration. First, each output is multiplied by a learned exponential gain.
    Second, the last boundary read also averages the boundary tokens' positions, normals and vectors
    with each head's attention weights, and these averages join the basis of the vector outputs.
    Finally, the log distance from a point to a slice's anchor becomes the log root-mean-square
    distance to the slice's tokens, which has no pole at the anchor.
  \item Every width, the off-lattice widths of the third wave included, has its own random order of
    the training cases, from which its subsets are taken.
  \item Runs are not bit-for-bit repeatable: nondeterminism alone moves a run about as much as a
    change of seed.
  \item All runs trained on \gpuname{}, one node of four GPUs per run with one case per GPU, and we
    count compute in \gpuhours{}, hours of one such GPU; \cref{tab:steptimes} gives the step times.
    In short test runs before the grid, widths 64 and 2,048 peaked at 49 and 247 of 275 GiB per GPU,
    width 2,048 processing its points in two chunks.
\end{itemize}

\begin{table}[h]
  \centering
  \caption{Seconds per step on one node of four \gpuname{}: the median over the last 2,000 steps of
    each full-data main run. At 12 layers, $t(w) = 0.839 + 0.158\,(w/512)^2$ seconds fits them.}
  \label{tab:steptimes}
  \small
  \begin{tabular}{@{}lrrrrrrrrrr@{}}
    \toprule
    Width, 12 layers & 64 & 96 & 128 & 192 & 384 & 512 & 768 & 1,024 & 1,536 & 2,048 \\
    Seconds per step & 0.82 & 0.85 & 0.85 & 0.86 & 0.94 & 1.00 & 1.18 & 1.36 & 2.48 & 3.26 \\
    \midrule
    Width $\times$ layers & \multicolumn{2}{c}{$192\times48$} & \multicolumn{2}{c}{$384\times24$}
      & \multicolumn{2}{c}{$384\times48$} & \multicolumn{2}{c}{$384\times96$} & & \\
    Seconds per step & \multicolumn{2}{c}{1.913} & \multicolumn{2}{c}{1.361} & \multicolumn{2}{c}{2.339}
      & \multicolumn{2}{c}{4.188} & & \\
    \bottomrule
  \end{tabular}
\end{table}

\paragraph{The learning rates.}
\label{app:rate}
The peak learning rate falls with width: $2.25\times10^{-3}$ at widths 64 to 192,
$1.125\times10^{-3}$ at 256 to 768, and $5.6\times10^{-4}$ at 1,024 to 2,048.
They come from a pilot sweep at 31,375 steps, whose best rate fell from $2.85\times10^{-3}$ at width
128 to $5.6\times10^{-4}$ or less at 2,048: we interpolated its log linearly in $\ln w$, gave width
64 the ratio to width 512 that width 128 has, and rounded each rate in log space to the nearest tested rate
($5.6\times10^{-4}$, $1.125\times10^{-3}$, $2.25\times10^{-3}$, or $4.5\times10^{-3}$).
Below full data the best rates are mostly higher, up to 16 times these at 29 cases (\cref{tab:lowrate}).

\paragraph{Pilot runs.}
\label{app:prefreeze}
Pilot runs at width 512 and full data, on an earlier version of the model and scored per field, chose
the recipe: the warmup-stable-decay schedule was within 2.8\% of cosine schedules of the same lengths
on pressure and better on velocity, and Muon with AdamW beat AdamW alone by 5.3\% on pressure at
125,500 steps.
They also showed that short runs scatter 1.8 times as much as full-length ones, which the checkpoint
noise of \cref{app:noise} models.
In one run, weight averaging (decay 0.9999) changed the error from the raw weights' by $+0.14\%$
(pressure) and $-0.47\%$ (velocity), so the grid trains without it.

\paragraph{Scoring.}
\label{app:scoring}
For a case with interior points $i$, each representing a mesh volume $V_i$, reference speed $\Uref$,
and reference dynamic pressure $\qref$, the velocity and pressure errors are
\begin{align}
  \epsU &= \frac{1}{\Uref}\left(\frac{\sum_i V_i \,\lVert \hat{\mathbf u}_i - \mathbf u_i\rVert^2}
    {\sum_i V_i}\right)^{1/2}, \\
  \epsp &= \frac{1}{\qref}\left(\frac{\sum_i V_i \,(\hat p_i - p_i)^2}{\sum_i V_i}\right)^{1/2},
\end{align}
where hats mark predictions and $p$ is the gauge pressure.
The near-body errors $\varepsilon_U^{\mathrm{near}}$ and $\varepsilon_p^{\mathrm{near}}$ are the same
sums over the interior points within one reference length of a body face, for the 280 validation
cases with a body.
$S_\mathrm{flow}$ (\cref{eq:sflow}) divides each error's mean over cases by that of the free-stream
prediction on the same cases, and takes the geometric mean of the four ratios; because the means
over cases are arithmetic, one failed case can move $S_\mathrm{flow}$.
The per-field results (\cref{app:perfield}) summarize $\epsp$ and $\epsU$ by the geometric mean over
cases, $\exp\!\big(\tfrac1n\sum_c \ln\varepsilon_c\big)$ for the error $\varepsilon_c$ on case $c$.

\subsection{Why width}
\label{app:width}
We scale \isla{} by width at 12 layers and 128 slices because a step's time grows slowly with width
and quickly with depth.
On \aerozoo{} it grows 1.44 times from width 384 to 1,024, for 6.9 times the parameters, or as
$N^{0.19}$, and 2.49 times from 12 to 48 layers at width 384 (\cref{tab:steptimes}).
In a one-GPU timing of an earlier \isla{} version on \drivaerml{}'s surface task, at 200,000 surface
points per step, it grew as $N^{0.17}$ from width 192 to 384 and as $N^{0.98}$ from 12 to 24 layers.
\Cref{app:depth} tests depth.

More slices or points per step cost more without lowering the error.
In 24 comparisons over three datasets, \aerozoo{} included, 512 slices instead of 128 were within
noise, at 1.1 to 1.3 times the \gpuhours{}.
A further comparison on \aerozoo{} at width 1,024 and 2,011 cases agrees: 512 slices scored 1.3\%
above 128 at 31,375 steps (95\% interval $-5.7$ to $+8.7\%$), within noise.
On \drivaerml{}, drawing more than 100,000 surface points per case per step, up to 600,000, changed
the surface-pressure error by at most 1.8\%, and on \aerozoo{}, 400,000 interior points per step tied
200,000.

\subsection{The grid}
\label{app:rulea}

\begin{figure}[h]
  \centering
  \includegraphics[width=0.48\linewidth]{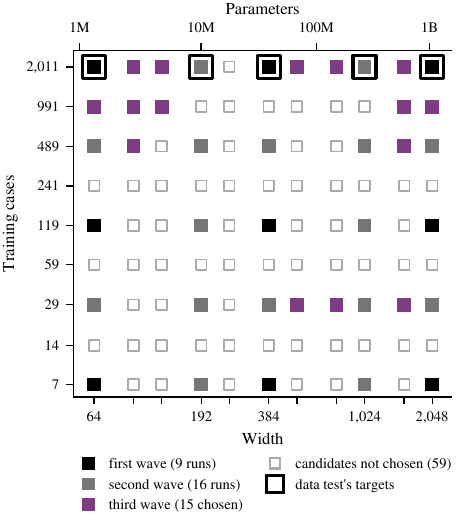}
  \caption{The grid: 40 runs over width and training cases, in three waves, with the 59 candidates
    the third wave did not pick.}
  \label{fig:design}
\end{figure}

A greedy uncertainty-sampling rule picks the third wave's 15 grid points from 74 candidates
(\cref{fig:design}), using the fit to the first two waves.
It takes the candidate with the largest ratio of the bootstrap variance of its prediction to its own
noise variance, updates the bootstrap covariance as if that point had been observed (a Gaussian
conditional update), and repeats until 15 grid points are picked.
On synthetic grids this rule narrowed the size exponent's interval more than a quasi-random draw, a
path along the best size for each $D$, or a mix of these placements did.
The width range stops at 2,048 because width 2,048 did not improve on width 1,024.

\subsection{The fit, its noise, and the tests' baselines}
\label{app:fitsettings}

\paragraph{The fit's settings.}
The Huber loss has threshold 0.02 on the log residuals, summed over checkpoints, and L-BFGS-B runs
from many starting points, which for the forms with an overfitting term include the fitted forms
without it.
The bounds are $E \in [10^{-6}, e^2]$, the exponents $\alpha, \beta, \sigma, \nu$ in $[0, 3]$,
and $\mu \in [0.1, 2]$.

\paragraph{The noise model and the weights.}
\label{app:noise}
We model the subset noise of a width's nested subsets as that of a mean of $D$ cases drawn without
replacement from 2,011, so its variance at $D$ is $\sdchain^2 f(D)$, with
\begin{equation}
  f(D) = \frac{1/D - 1/2011}{1/29 - 1/2011},
\end{equation}
and $\sdchain$, the subset noise at $D = 29$, fitted from the residuals of the runs below full data.
Each checkpoint's own noise grows as $S$ falls, as short pilot runs showed (\cref{app:prefreeze}),
\begin{equation}
  \sdend(S) = s_{\mathrm{full}} \max\!\big(1, (S/\Smax)^{-h_\mathrm{ckpt}}\big),
\end{equation}
with $s_{\mathrm{full}}$, the noise of a checkpoint at full length, and $h_\mathrm{ckpt}$ fitted by maximum
likelihood on the differences between the checkpoints of each run.
The forms with a steps term therefore weight each checkpoint by $1/\omega^2$, with $\sdrun$ the seed
standard deviation and
\begin{equation}
  \omega^2 = \frac{\sdrun^2 + \sdend(S)^2}{\sdrun^2 + s_{\mathrm{full}}^2},
\end{equation}
and scale its Huber threshold by $\omega$.
The weights come from a fit of the form without an overfitting term, with its steps term, to the
same checkpoints.
The forms without a steps term fit best checkpoints unweighted.

\paragraph{The 29-case retraining.}
\label{app:retrain}
At 29 cases the subset noise exceeds the effect of width: for two subsets it is a factor of 1.27
either way, while width 1,024 is 11\% below width 384.
Retraining width 2,048 on width 384's 29-case subset changed its error by $-30\%$, more than any
width effect (best checkpoints of 31,375-step runs).
Free of subset noise, width 2,048 is then 1.9\% worse than width 384, within its band of 4.1\%, and
halving its rate does not help ($+2.1\%$, within noise).
A rerun of the width-2,048 grid point at 29 cases differed by $+1.3\%$, within its band of 5.9\%.

\paragraph{Two-state crossflow cases.}
\label{app:crossflow}
On seven validation cases in the crossflow enclosure, a run's velocity error takes one of two levels
about a factor of two apart.
A run is in the higher state if, in geometric mean over the seven, its $\epsU$ exceeds $1/1.35$ of a
reference run's.
Of the 159 scored grid checkpoints, 68 are in the higher state, every checkpoint at 7 and 29 cases
among them.

\paragraph{Sensitivity fits.}
\label{app:sensitivity}
We run four sensitivity fits.
The first fixes $E$ at the solver's own error, from \aerozoo{}'s mesh study
(\cref{app:budget-errors}), to show how the exponents move with it; with $E$ fixed there, $\beta = 0.46$.
The second leaves out the 7-case runs, whose subsets miss several flow setups and whose errors are
near the free-stream score; without the 7-case runs, $\beta$ rises to 0.66 (0.52 to 0.80).
The third adds one fitted offset shared by all cooldown runs' final checkpoints, relative to the main
runs'; the offset is within noise and leaves $\beta$ within 0.01 of the main fit's.
The fourth, a diagnostic only and never a candidate law, adds a term that grows with the number of
epochs $n_{\mathrm{ep}} = 4S/D$ (four cases per step), $A_{\mathrm{ep}}\,(n_{\mathrm{ep}}/n_0)^{\xi}$
with $n_0 = 71{,}700$, the epochs at $D = 7$ and $\Smax$ steps.

\paragraph{Simple baselines.}
\label{app:simple}\label{app:power}
The simple baselines need no law:
\begin{itemize}[leftmargin=*,itemsep=1pt,topsep=2pt]
  \item for the data test, the nearest data size carried over, or a per-width power law in $D$;
  \item for the steps test, the 125,500-step checkpoint carried over, or a per-point power law in $S$;
  \item for the calibration test, the nearest fitted grid point.
\end{itemize}
The data and calibration tests give the law a margin of 0.5\% in its root-mean-square log error over
the baseline's.
On synthetic grids drawn from laws of the fitted form, the tests passed in 77 to 98\% (data), 86 to
98\% (steps), and 95 to 100\% (calibration) of trials, while a law that levels off in both $D$ and
$S$ passed the steps test in at most 2\%.

\subsection{Comparing runs}
\label{app:bands}
\Cref{tab:bands} gives the band behind each comparison of the paper.
A difference is \emph{marginal} when it exceeds its band by less than a factor of 1.25.
We make about 210 comparisons at 90\% confidence without correcting for multiplicity, so about one in
ten comparisons of an absent effect comes out better or worse by chance.

\begin{table}[h]
  \centering
  \caption{How each comparison is called better, worse, or within noise. Bands are two-sided, in ln
    error, at 90\% unless stated; $\sdrun$: the seed standard deviation at full data, 2.1\%.}
  \label{tab:bands}
  \footnotesize
  \begin{tabular}{@{}>{\raggedright\arraybackslash}p{0.23\linewidth}>{\raggedright\arraybackslash}p{0.37\linewidth}>{\raggedright\arraybackslash}p{0.16\linewidth}>{\raggedright\arraybackslash}p{0.14\linewidth}@{}}
    \toprule
    Comparison & Band & Typical width & Used in \\
    \midrule
    Two runs, from the fit's noise model & $\pm1.645\sqrt{\sdend(S_a)^2 + \sdend(S_b)^2}$, at each run's
      best-checkpoint step count & ratio 0.79 to 1.26 (rate sweep), 0.84 to 1.20 or wider (recipe checks)
      & \cref{app:seeds,app:recipe} \\
    Two single seeds & seed band $\pm1.645\sqrt2\,\sdrun$ & ratio 0.95 to 1.05 & \cref{app:seeds} \\
    Two sets of seeds & 90\% $t$ interval of the difference of mean ln errors (Welch--Satterthwaite where
      the variances differ) & & \cref{fig:robust}a, \cref{app:seeds},
      \cref{fig:levers} (at 95\%) \\
    One run vs.\ a three-seed mean & from the seeds & $-4.5$ to $+4.7\%$ & \cref{app:wd} \\
    Two single runs, 489 cases & from the seeds & about $\pm5.5\%$ & \cref{app:wd} \\
    \Cref{fig:robust} bands & (a) width 384's three-seed mean $\pm$ the band for two three-seed means;
      (b) width 256 $\pm$ the band for three seeds vs.\ one run; (c) width 384's mean $\pm$ the band for
      two five-seed means & (b) $\pm4.5\%$ & \cref{sec:robust} \\
    GeoTransolver, one run vs.\ one & $t_{0.95,5}\sqrt2\,s$, $s$ the s.d.\ of six seeds at width 256
      (\aerozoo{} v1.2, cosine schedule; 1.9\%) & 5.4\% & \cref{app:geo} \\
    GeoTransolver, three seeds vs.\ one & $t_{0.95,7}\,s_p\sqrt{1/3+1}$, $s_p = 2.0\%$ pooled over the six
      seeds and three at the largest width (v1.3; 2.4\%) & 4.5\% & \cref{app:geo} \\
    \drivaerml{} surface, width vs.\ width 384 & $\pm1.645\,s\sqrt{1/n_w + 1/n_{384}}$, $s$ the pooled
      seed s.d.\ at that size (3.1\% at 6 and 25 car cases, 2.1\% at 400; at 100 the larger of the 25-
      and 400-case values), never below 0.0064 & 2.2\% at 400 & \cref{app:drs} \\
    Points: pooled $\bar r$ & $t$ interval, 10 degrees of freedom (\aerozoo{}) or 4 (\drivaerml{}), from
      the run noise & & \cref{app:points,app:drsv} \\
    Points: one cut vs.\ full points & from the seeds & $\pm2.7\%$ (three widths), $\pm3.3\%$ (two) &
      \cref{sec:points}, \cref{app:points} \\
    Points: one run vs.\ full points & $\pm t_{0.95,5}\sqrt2\,s_{31}$, $s_{31}$ the seed s.d.\ at
      31,375 steps (1.6\%) & $\pm4.7\%$ & \cref{fig:points} \\
    \drivaerml{} volume, one cut & $\pm t_{0.95,4}\sqrt{s_c^2 + s_a^2}$, $s_c$ the full-data runs' seed
      s.d., $s_a$ the larger of $s_c$ and the cut runs' & & \cref{app:drsv} \\
    29-case retraining & $\pm t_{0.95,6}\,s_p$, $s_p$ the pooled seed s.d.\ at full data & 4.1\%; a rerun 5.9\%
      & \cref{app:retrain} \\
    Pretraining vs.\ from scratch & $\pm1.645\sqrt{\sigma_F^2 + \sigma_D^2/n}$ (\cref{app:transfer})
      & 3.5, 4.0, 5.8\% & \cref{app:transfer} \\
    Depth & 95\% interval from $\sdrun$; for three deep seeds also their own spread & & \cref{app:depth} \\
    Ensembles & 95\%: a bootstrap of the 290 validation cases with a leave-one-seed-out jackknife & &
      \cref{app:ensembles} \\
    \bottomrule
  \end{tabular}
\end{table}

\FloatBarrier
\section{Width at 12 layers, and the plateau's robustness}

\subsection{Best checkpoints and steps}

\begin{figure}[h]
  \centering
  \includegraphics[width=\linewidth]{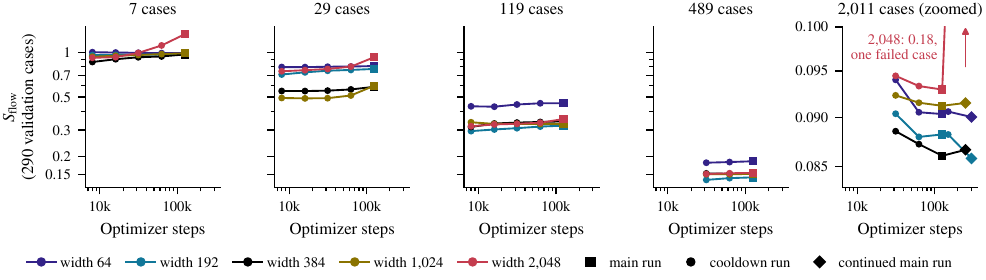}
  \caption{Steps help little at full data and raise the wider models' error at 7 and 29 cases.
    Squares: main runs; circles: cooldown runs; diamonds: continued main runs.}
  \label{fig:curves}
\end{figure}

Among the lattice widths, width 384 has the lowest error at 7 and 2,011 cases, width 1,024 at 29,
and width 192 at 119 and 489 (\cref{fig:plateau}), and over all widths the runner-up is 0.9 to 12\%
above the best.
At 991 cases, which the third wave filled only with widths 64 to 128 and 1,536 to 2,048, width 96 is
lowest.
Steps help little at full data: four times the steps, from 31,375 to 125,500, lower the lattice
widths' error by 1.2 to 3.9\%, and every width's by at most 5\% (\cref{fig:curves}).
Continuing the main runs of every width but 1,536 to 251,000 or 300,000 steps, two to 2.4 times as
many, changes the error by $-2.7$ to $+0.7\%$, within noise, except at width 2,048,
where one validation case fails (\cref{app:failed}).

\subsection{Fixed compute}
\label{app:compute}
\begin{figure}[h]
  \centering
  \includegraphics[width=\linewidth]{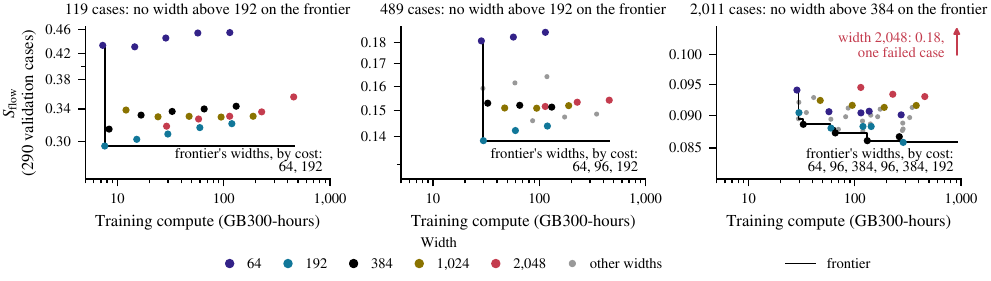}
  \caption{No width above 384 lies on the compute-optimal frontier at 119, 489, or 2,011 cases.
    Training cost only.}
  \label{fig:compute}
\end{figure}

A checkpoint of width $w$ at $S$ steps costs $4\,S\,t(w)/3600$ \gpuhours{}, with $t(w)$ that width's
step time (\cref{tab:steptimes}).
A cooldown checkpoint costs all its steps, including those of the main run before it branches off,
and the cost counts training only, without scoring or the simulation cases.
The compute-optimal frontier at each training-set size is the lowest $S_\mathrm{flow}$ reached at or
below each cost by any width and checkpoint of the grid (\cref{fig:compute}).
At full data the frontier reaches width 384 at 125,500 steps and 131 \gpuhours{}, and one later
checkpoint, width 192 at 300,000 steps and 285 \gpuhours{}, lowers it by 0.3\%, within noise.
No width above 384 lies on the frontier at 7, 119, 489, 991, and 2,011 cases, and width 1,024 joins
it only at 29 cases.
Data still help at equal cost: at 131 \gpuhours{}, going from 489 to 2,011 cases lowers
$S_\mathrm{flow}$ from 0.151 to 0.086, by 43\%.
\Cref{fig:plateau}b fixes the budget instead: a budget of $B_\mathrm{GPU}$ \gpuhours{} buys
$3600\,B_\mathrm{GPU}/(4\,t(w))$ steps on width $w$, and that width's $S_\mathrm{flow}$ there is
interpolated linearly in $\ln S_\mathrm{flow}$ as a function of $\ln S$ between its own full-data
checkpoints, with no point outside them.
Short budgets also use full-data runs of 16,000 steps, and long ones the main runs of widths 64 to
192, 512, and 768 continued to 300,000 or 251,000 steps; these runs enter no fit or test.

Read as isoFLOP profiles, in the second approach of \citet{hoffmann2022training},
\cref{fig:plateau}b gives a lowest-error size at each of 11 budgets about $\sqrt{2}$ apart from 7 to
228 \gpuhours{}.
It is the vertex of a quadratic in $\ln N$ fitted to $\ln S_\mathrm{flow}$ over the five widths
around the profile's lowest point.
From 14 to 228 \gpuhours{} it lies between 16M and 22M, and the least-squares slope of its logarithm
on $\ln B_\mathrm{GPU}$ is 0.04 (90\% interval $-0.25$ to $0.42$, from 2,000 redraws of each
checkpoint's error with the seed noise of \cref{app:noise}).
Other choices give slopes from $-0.04$ to 0.23: windows of three and seven widths give $-0.04$ and 0.21, budgets from 7 to 228
give 0.23 ($-0.01$ to 0.47), and the plain lowest width, 384 at every budget from 14 to 228,
gives 0.

The data-constrained law of \citet{muennighoff2023scaling} replaces the parameter count $N$ by an
effective count $N' = U_N + U_N \rho_N\,(1 - e^{-R_N/\rho_N})$, where $R_N = N/U_N - 1$ counts the
parameters beyond $U_N$ and $\rho_N \approx 5.3$ is their fitted decay constant.
Excess parameters lose value over a scale of $\rho_N U_N$, so $N'$ approaches
$(1 + \rho_N)\,U_N$, 6.3 times $U_N$: 4.0B with interior points as tokens, where $N'$ is still 1.03B
at $N = 1.05$B, and about 410M with boundary faces as tokens.
The law, with Chinchilla's fitted constants, $\rho_N$ and its counterpart for data
from \citet{muennighoff2023scaling}, and 800,000 interior points per step (200,000 for each of four
cases) as tokens, puts its lowest loss at 580M to 1.4B over the same budgets, growing as
$B_\mathrm{GPU}^{0.31}$.
Above 1.05B, beyond the widest model we ran, it uses the fitted step time $t(w)$.
Boundary faces as tokens, the constants of \citet{muennighoff2023scaling} or
\citet{besiroglu2024chinchilla}, or a quarter of the tokens per step give 280M to 1.8B and exponents
of 0.27 to 0.36; among our ten widths, the law's best is width 1,024 or wider at every budget.

\gpuhours{} differ from FLOPs here: below width 512 a step costs nearly the same at every width
(0.82 to 0.94 seconds from width 64 to 384), so a budget buys about the same steps for every small
width.
Counted in parameter-steps instead, $N$ times the steps, which is proportional to FLOPs at fixed
tokens per step, the same checkpoints give profiles over the fivefold range where widths 96 to 384
are all measured and each profile's lowest point has measured widths on both sides.
There the lowest-error size rises from 2.8M to 7.8M, a slope of 0.77 (0.51 to 0.94); windows of
three widths and the plain lowest width give 0.81 (0.13 to 1.29) and 0.70 (0.04 to 1.22).
This slope holds over that range only: the size it reaches lies within the interval of the
fixed-steps best size $N^*$ (21M, 90\% interval 3.3M to 43M; \cref{sec:size}), and larger models do
not help at full steps (\cref{fig:plateau}a).

\subsection{The best size as data grow}

At each lattice size, the best-size quadratic of \cref{sec:compare} is fitted to the five lattice
widths' best checkpoints ($\ln S_\mathrm{flow}$ as a function of $\ln N$).
Its vertex, clipped to a factor of $e$ outside the range of widths, is the measured best size $N^*$.
A parametric bootstrap of 20,000 draws about each fitted curve refits the quadratic at every size
and recomputes the slope of $\ln N^*$ on $\ln D$ over the five.
Each width's noise has standard deviation $\sqrt{s_\mathrm{run}^2 + s(D)^2}$, with $s_\mathrm{run} =
0.021$ the pooled seed standard deviation of the three-seed runs of \cref{sec:robust}, and
$s(D) = s_{29}\sqrt{f(D)}$ the subset noise of \cref{app:noise}, zero at full data.
We use $s_{29} = 0.10$, near the 29-case retraining (\cref{app:retrain}); the final fit's
$s_{29} = 0.15$ is an upper bound, since it also absorbs the law's misfit.
The best size is 97M at 7 cases, with an interval over the whole search range (0.48M to 2,900M),
68M (38M to 220M) at 29, 91M (56M to 230M) at 119, 77M (52M to 150M) at 489, and 21M (3.3M to 43M)
at 2,011 (90\% intervals).

\begin{figure}[h]
  \centering
  \includegraphics[width=0.48\linewidth]{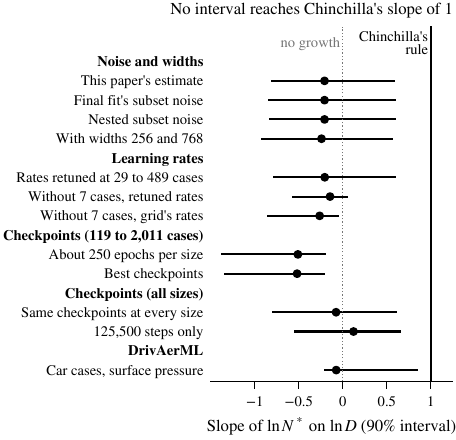}
  \caption{In no check does the measured best size grow detectably with data, and no interval reaches
    1. Slope of $\ln N^*$ on $\ln D$, with 90\% intervals.}
  \label{fig:nstar}\label{tab:nstar}
\end{figure}

The slope is $-0.21$ ($-0.80$ to $0.59$), and $-0.21$ ($-0.84$ to $0.60$) at the final fit's
$s_{29}$ (\cref{fig:nstar}); neither epochs nor checkpoints drive it.
At equal epochs, each size takes one checkpoint at about 250 epochs, $4S/D$: 119 cases at 8,000
steps (269 epochs), 489 at 31,375 (257), and 2,011 at 125,500 (250).
The slope is then $-0.51$ ($-1.37$ to $-0.20$), beside $-0.52$ ($-1.34$ to $-0.22$) for the best
checkpoints at the same three sizes.
Fixed checkpoints give $-0.08$ ($-0.79$ to $0.60$) for the best of the three that every size has,
and $+0.12$ ($-0.54$ to $0.65$) for 125,500 steps alone.
Each width's subset noise can also be correlated across sizes, at $\rho^k$ for sizes $k$ places
apart on the lattice, or as the nested subsets' running mean implies, $\sqrt{f(D_2)/f(D_1)}$ for
$D_1 < D_2$ (0.44 to 0.49 between neighbors).
The interval barely moves: $\rho = 0.5$, $\rho = 0.9$, and the running mean all give $-0.83$ to
$0.59$.
Retuned rates at 29 to 489 cases give $-0.21$ ($-0.79$ to $0.59$; \cref{app:lowrate}), the per-field
errors $-0.04$ and $0.00$ (\cref{tab:perfield}), and \drivaerml{} $-0.07$ (\cref{app:drs}).

Widths 256 and 768 add six runs on the grid's design and learning rate, each width on its own nested
subsets: width 256 (17.4M parameters) at 29, 119, 489, and 2,011 cases, and width 768 (150M) at 119
and 489.
With the grid's width-768 runs at 29 and 2,011 cases, every size from 29 cases up has seven widths,
and the slope is $-0.24$ ($-0.91$ to $0.56$).
Width 768 is then lowest at 119 cases, 5.8\% below width 192, within the noise from their different
subsets.
At 2,011 cases width 2,048 trails width 384 by 12\% at 8,000 steps and 8.0\% at 125,500, so the
fewer steps at small $D$ make this ``no growth'' conservative.
The runs also overfit with epochs at small $D$, which the data-constrained law does not model;
\citet{bryant2026practical} fit each run's lowest validation loss, so their form leaves this rise to
early stopping, as our best checkpoints do.

\subsection{The learning-rate sweep and three seeds}
\label{app:seeds}

\begin{figure}[h]
  \centering
  \includegraphics[width=0.48\linewidth]{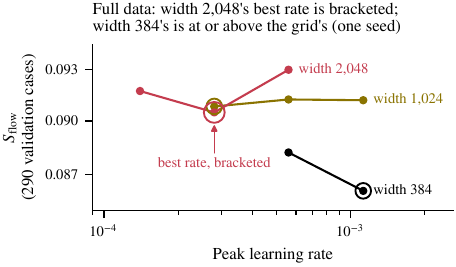}
  \caption{At full data, width 2,048's best rate is bracketed at $2.8\times10^{-4}$, and width 384's
    is at or above the grid's.}
  \label{fig:seeds}
\end{figure}

At the grid's rates, width 2,048 is 8.0\% worse than width 384 at full data, so we swept the rate at
widths 384, 1,024, and 2,048 (\cref{fig:seeds}).
A best rate is bracketed when a rate on each side of it is worse, as at width 2,048
($2.8\times10^{-4}$); width 384's is $1.125\times10^{-3}$ or more (the grid's rate), and width
1,024's $2.8\times10^{-4}$ or less.
With each width at its best rate, single seeds of widths 1,024 and 2,048 are 5.5\% and 5.1\% worse
than width 384, beyond the seed band ($-4.7$ to $+4.9\%$) but within the final fit's band.
The wider widths had three rates to pick from and width 384 had two, so selection slightly favors
them.
Two more seeds then trained at widths 384 and 1,024 at the grid's rates ($1.125\times10^{-3}$ and
$5.6\times10^{-4}$) and at width 2,048 at $2.8\times10^{-4}$.
Over the three seeds, at fixed steps, width 2,048 is 2.4\% worse than width 384 (90\% interval
$-0.9$ to $+5.8\%$) and width 1,024 is 1.7\% worse ($-1.6$ to $+5.0\%$), both within noise
(\cref{fig:robust}a).
Width 1,024's seeds ran above its best rate, so its 1.7\% slightly overstates the cost of width.
Width 384's first seed was the best of its three, so the single-seed grid runs, in which width 2,048
is 8.0\% worse, overstate the gap too.

\subsection{Learning rates below full data}
\label{app:lowrate}
The grid's rates were tuned at full data, so each of the 15 lattice grid points at 29, 119, and 489
cases also trained at three to six rates, from 0.5 to 32 times its width's grid rate, in runs of
3,200 to 62,750 steps.
Rates and lengths were added wherever a grid point's best checkpoint was at the edge of those tried,
and its tuned error is its best checkpoint over all of them (\cref{tab:lowrate}).

\begin{table}[h]
  \centering
  \caption{Below full data the best learning rate rises as the data shrink. One seed per run (about
    6\% noise); $^\dagger$: at the edge of the rates or run lengths tried.}
  \label{tab:lowrate}
  \small
  \begin{tabular}{@{}rrrrrr@{}}
    \toprule
    & \multicolumn{5}{c}{Best rate ($\times$ grid rate) and change in $S_\mathrm{flow}$ (\%), by width} \\
    \cmidrule(l){2-6}
    Cases & 64 & 192 & 384 & 1,024 & 2,048 \\
    \midrule
    29 & $1\times$ (0) & $8\times$ ($-25$)$^\dagger$ & $16\times$ ($-21$) & $16\times$ ($-12$) & $4\times$ ($-1.5$)$^\dagger$ \\
    119 & $8\times$ ($-30$) & $4\times$ ($-13$) & $4\times$ ($-22$) & $8\times$ ($-14$) & $2\times$ ($-6.0$) \\
    489 & $2\times$ ($-9.1$) & $1\times$ (0) & $2\times$ ($-2.1$) & $2\times$ ($-3.1$) & $1\times$ (0)$^\dagger$ \\
    \bottomrule
  \end{tabular}
\end{table}

At every width from 192 to 1,024 the best rate rises as the data shrink: 1 to 2 times the grid's at
489 cases, 2 to 8 times at 119, and up to 16 times at 29.
The best runs also shorten, to 3,200 to 8,000 steps at 29 and 119 cases.
On one seed each, tuning lowers $S_\mathrm{flow}$ by 6 to 30\% at 119 cases, by 12 to 25\% at widths
192 to 1,024 at 29 cases, and by at most 9\% at 489; at equal steps the higher rates still gain 7 to
29\%.
At width 2,048 the best rates gain at most 6\%, and at width 64 with 29 cases the error stays near
the free-stream score.
High rates can also spoil a run: at 29 cases, width 1,024 at 8 times its rate has 22 validation
cases with $\epsU$ above 3 at 8,000 steps, though no tuned grid point's best checkpoint has such a
case.

Three seeds of width 384's tuned runs put the noise per run at 5.8\% at 29 and 119 cases (95\%
interval 3.5 to 17\%), about three times the 2.1\% at full data.
At that noise a best checkpoint, picked among 8 to 21, needs a gain of about 20\% to pass, which
width 64 at 119 cases (30\%) and width 192 at 29 (25\%) reach.
On three-seed means, tuning lowers width 384's error by 20\% at 29 cases and by 12\% at 119, both
beyond noise.
The gains come from the harder half of the cases (14 to 31\%, while the easier half changes by $-6$
to $+9\%$) and survive dropping the 10 hardest cases.

With tuned rates the measured best size is 50M (90\% interval 36M to 72M) at 29 cases, 34M (18M to
57M) at 119, and 58M (34M to 133M) at 489, compared with 68M, 91M, and 77M at the grid's rates.
Its slope in $\ln D$ stays $-0.21$ ($-0.79$ to $0.59$; \cref{fig:nstar}).
Of the five lattice widths, 192 or 384 is still lowest, or within noise of the lowest, at every
training-set size.
Without the 7-case point, which is near the free stream and trained at the grid's rates, the slope
is $-0.15$ ($-0.56$ to $0.05$) tuned and $-0.26$ ($-0.84$ to $-0.05$) at the grid's rates.
Two grid points at width 2,048, at 29 and 489 cases, leave the rate's edge open.
A lower rate that cut its 489-case error by 3 or 5\% would move $N^*$ there to 80M or 108M, and the
slope to $-0.18$ or $-0.16$ (upper bound 0.62 or 0.65).

Tuning also shrinks the bend in the data exponent.
Averaged over the lattice widths, the local exponent from 119 to 489 cases is 0.435 tuned and 0.549
at the grid's rates, and from 489 to 2,011 cases it is 0.362 and 0.383.
The bend thus falls from 0.166 to 0.074 as picked, or to 0.07 to 0.13 once selection is allowed for.
Because the 991-case runs were not retuned, the exponent of 0.32 from 991 to 2,011 cases
(\cref{sec:tests}) could fall by about 0.02 to 0.03.

\subsection{Weight decay}
\label{app:wd}
At 2,011 cases, widths 384 and 2,048 each trained two more main runs of 125,500 steps, with their
cooldown runs, that differ only in weight decay from the first seed's runs at the default of
$10^{-4}$ (\cref{tab:wd}).
Width 2,048's learning rate is four times lower, so its weight-decay values are about four times
larger, for the same decay per step (learning rate times weight decay).
On validation cases, the lighter decay is within noise of the default at both widths and the
stronger one is worse, while on training cases every decay raises the error.
The cooldown runs agree: compared with the first seed's, the lighter decay changes the error
by $-1.2$ to $+1.4\%$, and the stronger raises it by 8.2 to 22\%.
Width 2,048 is 1.8\% above width 384 at the lighter decays and 2.4\% at $10^{-4}$.
On pressure, gains above 6.6\% at width 2,048 are ruled out.
On velocity, $10^{-1}$ lowers width 2,048's error by 3.6\%, beyond its band, while $3\times10^{-2}$
lowers width 384's by 1.7\%, so the gap between them does not change beyond noise.

\begin{table}[h]
  \centering
  \caption{Stronger weight decay raises the training-case error and lowers no validation error beyond
    noise. Main runs at 2,011 cases and 125,500 steps; change from three seeds at $10^{-4}$.}
  \label{tab:wd}
  \small
  \begin{tabular}{@{}rlrlrr@{}}
    \toprule
    & & \multicolumn{2}{c}{Validation cases} & \multicolumn{2}{c}{Training cases} \\
    \cmidrule(lr){3-4} \cmidrule(l){5-6}
    Width & Decay & $S_\mathrm{flow}$ & Change (\%), 90\% interval & $S_\mathrm{flow}$ & Change (\%) \\
    \midrule
    384 & $10^{-4}$ & 0.0888 & & 0.0327 & \\
    & $3\times10^{-2}$ & 0.0900 & $+1.3$ ($-3.3$ to $+6.1$) & 0.0352 & $+7.6$ \\
    & $10^{-1}$ & 0.0956 & $+7.6$ ($+2.8$ to $+12.7$) & 0.0561 & $+71$ \\
    \midrule
    2,048 & $10^{-4}$ & 0.0909 & & 0.0216 & \\
    & $10^{-1}$ & 0.0916 & $+0.7$ ($-3.8$ to $+5.5$) & 0.0265 & $+23$ \\
    & $4\times10^{-1}$ & 0.1115 & $+23$ ($+17$ to $+28$) & 0.0811 & $+275$ \\
    \bottomrule
  \end{tabular}
\end{table}

At 489 cases and 31,375 steps, with one seed per run, width 2,048 at twice its grid rate and width
384 at its grid rate and twice it each trained with weight decays of $10^{-4}$, $3\times10^{-2}$,
and $10^{-1}$.
Compared with the same width's $10^{-4}$ run at the same rate, every decay changes $S_\mathrm{flow}$
by $-1.8$ to $+5.1\%$, within noise, and width 2,048's better decay, $10^{-1}$, rules out a gain
above 2.0\%.
At each width's best decay, width 2,048 is 4.0\% below width 384 and 4.9\% above width 192, the
grid's best width at 489 cases, both within noise.

\subsection{GeoTransolver}
\label{app:geo}
GeoTransolver \citep{adams2025geotransolver} trains at 2,011 cases from 1.8M to 437M parameters,
with the peak rate $10^{-3}(256/w)^{0.6}$ for width $w$; at width 1,024, halving the rate did not
help.
Averaged over three seeds (42, 43, and 44), the largest model is worse at fixed steps than one run
of width 256 (28M) by 6.2\% (90\% interval $+1.6$ to $+11.0\%$), beyond its band of 4.5\%
(\cref{tab:bands}).
As for \isla{}, the best size at each $D$ is the vertex $c$ of a quadratic $a + b(\ln N - c)^2$ in
$\ln N$ fitted to ln error ($b \ge 0$), clipped to the width range, and a 2,000-draw parametric
bootstrap gives the interval of its change from 119 to 2,011 cases.
On $S_\mathrm{flow}$ the best size is clipped at the smallest width (1.8M) at 2,011 cases and is
7.9M at 119, so it does not grow with data.
The 119-case profile, near the free-stream score, cannot separate the widths, though: there every
width scores 0.96 to 0.99.
The sweep's width-256 run falls 2.0 standard deviations below the six seeds' mean, an offset that
may come from the schedule or the dataset version.

\subsection{\drivaerml{}'s surface task}
\label{app:drs}
On the \aerozoo{} paper's 48 test cases and its metric, which averages the per-case relative $L^2$
surface-pressure error arithmetically over cases (this study uses the geometric mean),
\isla{}'s best error is 0.0394.
That is within 0.0001 of that paper's best Transolver error (0.0393) and 28\% above the floor it
fits for Transolver, $L_{\mathrm{irr}} = 0.0309$ (95\% interval 0.0247 to 0.0365).
At each training-set size, each width's mean best checkpoint over its seeds is compared with width
384's (\cref{tab:bands}).
At 25 car cases, a second draw of the subset makes widths 384 and 2,048 worse by 7\% (marginal) and
12\%, beyond the band.
At each training-set size from 6 to 400 car cases, the measured best size is the vertex of a
quadratic through the lowest-error width and its two neighbors, and its slope in $\ln D$ over the
four sizes is $-0.07$ (90\% interval $-0.21$ to $+0.84$).
On simulated grids with a flat best size, this design finds no growth in 86 to 94\% of trials.
A quadratic over all widths, as on \aerozoo{}, gives $+0.31$ ($-0.04$ to $+0.67$) at the subset
noise measured by a second draw of the 25-case subset, and $+0.31$ ($-0.67$ to $+1.38$),
inconclusive, if that noise is as large as the seed noise.

\subsection{Recipe checks}
\label{app:recipe}\label{app:recipe-results}
Three checks, scored per field, test choices that the grid holds fixed.
\emph{A held-out family.} Width 512 trains without the streamlined family, the family least like the
other six by a geometry-only distance, on nested subsets of 119, 489, and 1,772 cases, and is scored
on that family's 255 cases.
The unseen family's error still falls with data: its slopes in $\ln D$ are $-0.52$ ($-0.64$ to
$-0.40$) on pressure and $-0.30$ ($-0.44$ to $-0.17$) on velocity, consistent with the trained
families' $-0.37$ and $-0.20$.
At 1,772 cases its pressure error (0.0178) is below the trained families' (0.0263).
\emph{Diversity.} At 489 cases and widths 384 and 1,024, drawing the cases from two or four families
instead of seven changes neither error beyond noise, both on the 139 cases of the two families that
every subset contains and on all 290.
\emph{Batch.} At width 512 and full data, batches of 8 to 32 at equal cases processed, with the peak
rate scaled by the square root of the batch over 4, are within noise of batch 4, and none has a
higher error.
These bands come from the final fit's noise model and span a ratio of 0.84 to 1.20 or wider, so they
cannot detect effects of a few percent.

\FloatBarrier
\section{Drag, lift, and surface errors}
\label{app:engmetrics}
Every engineering error falls with data and none falls with width; from 489 to 2,011 cases all but
the median drag error fall more slowly than $S_\mathrm{flow}$ (\cref{tab:engmetrics}).
These errors are \aerozoo{}'s boundary-task metrics plus one of ours, scored on the main runs' final
checkpoints (125,500 steps) over the 280 validation cases with a body.
The drag error $\varepsilon_{C_F}$ is the relative error of the predicted force coefficient along
the fastest inlet's flow direction, and $\varepsilon_C$ the same for the whole force vector.
Our cross-flow error $\varepsilon_X$ is the relative error of the force perpendicular to that
direction, with $\varepsilon_C$'s floor of 0.05 on the true value; it takes lift and side force
together, since \aerozoo{} stores no lift axis to separate them.
Lift and side force are the hardest: the cross-flow force is about half the drag at the median, and
a third of the cases fall below the floor.
All three are fractions of the true value, while the surface-pressure error
$\varepsilon_{C_p}$ and wall-shear error $\varepsilon_\tau$ are area-weighted root-mean-square
errors over the body, divided by the reference dynamic pressure $\qref$.
Intervals are 90\% case-bootstrap intervals (2,000 resamples, shared by all checkpoints); the width
slopes also include the seed noise of the three-seed runs at 2,011 cases, whose standard deviation
is 5.8\% for the median drag error and 2.1\% for $S_\mathrm{flow}$.

\begin{table}[h]
  \centering
  \caption{Every engineering error falls with data, most more slowly than $S_\mathrm{flow}$, and none
    falls with width (2,011 cases, fixed steps).}
  \label{tab:engmetrics}
  \footnotesize
  \setlength{\tabcolsep}{3pt}
  \begin{tabular}{@{}lllllll@{}}
    \toprule
    Error & \begin{tabular}[b]{@{}l@{}}Median\\(5 widths)\end{tabular} & Mean & Within 5\% & Within 2\%
      & \begin{tabular}[b]{@{}l@{}}Slope in $\ln D$,\\489 to 2,011\end{tabular}
      & \begin{tabular}[b]{@{}l@{}}Slope in $\ln N$\\at 2,011\end{tabular} \\
    \midrule
    Drag $\varepsilon_{C_F}$ & 0.084--0.107 & 0.21--0.26 & 27--38\% & 12--18\% & $-0.31$ ($-0.37$ to $-0.25$) & $+0.017$ ($-0.013$ to $+0.048$) \\
    Whole force $\varepsilon_C$ & 0.22--0.24 & 0.27--0.32 & 4--8\% & 0--2\% & $-0.18$ ($-0.22$ to $-0.15$) & $+0.004$ ($-0.010$ to $+0.018$) \\
    Cross-flow $\varepsilon_X$ & 0.31--0.35 & 0.40--0.45 & 4--8\% & 1--3\% & $-0.19$ ($-0.22$ to $-0.15$) & $+0.020$ ($+0.002$ to $+0.037$) \\
    Surface pressure $\varepsilon_{C_p}$ & 0.26--0.31 & 0.53--0.61 & & & $-0.11$ ($-0.15$ to $-0.09$) & $+0.021$ ($+0.010$ to $+0.032$) \\
    Wall shear $\varepsilon_\tau$ & 0.0057--0.0067 & 0.017--0.019 & & & $-0.13$ ($-0.17$ to $-0.09$) & $+0.019$ ($+0.004$ to $+0.033$) \\
    $S_\mathrm{flow}$ & \multicolumn{2}{l}{0.086--0.093} & & & $-0.39$ ($-0.46$ to $-0.32$) & $+0.005$ ($-0.003$ to $+0.013$) \\
    \bottomrule
  \end{tabular}
\end{table}

\FloatBarrier
\section{Depth and seed ensembles}

\subsection{Depth}
\label{app:depth}
Width 192 at 48 layers and width 384 at 24, 48, and 96 layers train with the grid's recipe, each at
its width's grid rate and at half of it.
The better rate's runs continue: width 384 at 48 layers to 125,500 steps, with three seeds at
62,750, and width 192 at 48 layers and width 384 at 96 to 62,750.
Each deep model is compared with 12-layer models at equal steps (the same width), at equal parameters
(the 12-layer line at the same count), and at equal compute (a 12-layer model trained for as many
\gpuhours{}, from the step times of \cref{tab:steptimes}).
A change is better when its 95\% interval from the seed noise excludes zero; where all three
$384\times48$ seeds are scored, their own spread must agree too.
Because picking the better of two rates favors depth by an expected 1.2\%, \cref{tab:depth} marks
the changes that this bias would undo.

\begin{figure}[h]
  \centering
  \includegraphics[width=\linewidth]{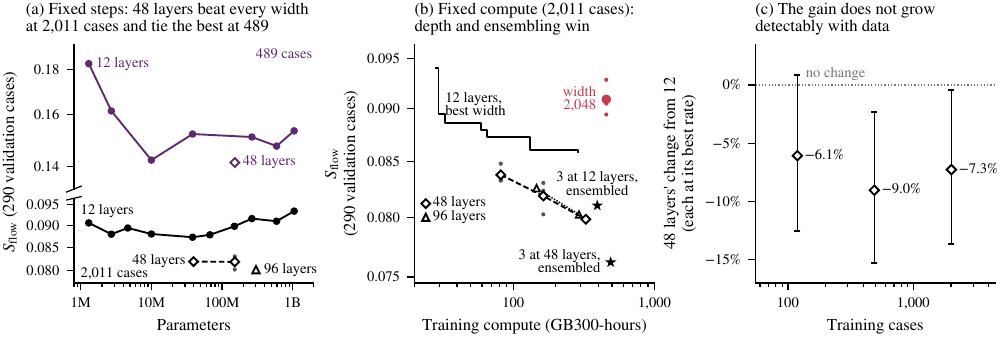}
  \caption{Depth and ensembling lower the error where width does not, at fixed steps and the grid's rate
    (a) and at fixed compute (b); at each model's best rate, the gain does not grow detectably with data (c).}
  \label{fig:depth}
\end{figure}

At full data (\cref{fig:depth}), the three seeds of $384\times48$ (152M parameters) score 0.0803,
0.0823, and 0.0830 at 62,750 steps (mean 0.0819).
The mean is 6.6\% below the mean of eight $384\times12$ seeds at equal steps (0.0877; 95\% interval
$-11.3$ to $-1.7\%$) and 7.1\% below $384\times12$ trained for as many \gpuhours{} ($-13.0$ to
$-0.8\%$).
Seed 42, the lowest of the three, trains on to 125,500 steps and scores 0.0798, below every 12-layer
width's best checkpoint (0.086 to 0.093).
That is 7.3\% below the 12-layer run of the same width and seed at equal steps and 10.9\% below width
768, with as many parameters, at equal compute, both beyond noise.
It is also 7.0\% below the best of the 68 12-layer checkpoints that its compute buys, a best of many
and so low by selection.
At 48 layers, no other width is better beyond noise (\cref{app:width48}), and the gain from
depth levels off between 48 and 96 layers: 96 layers score 0.0826 and 0.0802 at 31,375 and 62,750
steps, within noise of the 48-layer seeds' mean.

Below full data, $384\times48$ trains on the grid's nested subsets at 119 and 489 cases, at one to
eight times the grid's rate.
At each depth's best rate and checkpoint, 48 layers are 6.1\% lower at 119 cases ($-12.5$ to
$+0.9\%$, within noise), 9.0\% lower at 489 ($-15.3$ to $-2.3\%$), and 7.3\% lower at 2,011 ($-13.6$
to $-0.4\%$).
The gain at 119 cases is unresolved: three 12-layer seeds at the comparator's rate and length have
a standard deviation of 6.8 to 9.1\%, three to four times the full-data seed noise, and span 20\%.
So the growth of the gain from 119 to 2,011 cases, 1.3\% ($-9.2$ to $+10.7\%$), is not detectable.
At equal compute below full data the gain is not established: at the grid's rate the deep model is 2
to 11\% worse than the best 12-layer checkpoint that its compute buys.

\begin{table}[h]
  \centering
  \caption{At full data, depth lowers $S_\mathrm{flow}$ at fixed steps and at fixed compute. Change
    (\%) from 12-layer models; bold: beyond noise (95\%); $^\dagger$: not beyond noise with the
    rate pick's 1.2\% bias added back.}
  \label{tab:depth}
  \small
  \begin{tabular}{@{}lrrrrrr@{}}
    \toprule
    & & & & & \multicolumn{2}{c}{Equal compute} \\
    \cmidrule(l){6-7}
    Width $\times$ layers & Parameters & Steps & $S_\mathrm{flow}$ & Equal steps & Equal parameters
      & Same width \\
    \midrule
    $192\times48$ & 39.6M & 31,375 & 0.0840 & $\mathbf{-7.1}^\dagger$ & $-3.8$ & $-4.6$ \\
    & & 62,750 & 0.0819 & $-6.9$ & $-7.7$ & $-7.1$ \\
    $384\times24$ & 76.3M & 31,375 & 0.0844 & $\mathbf{-5.8}^\dagger$ & $-5.9$ & $-4.5$ \\
    $384\times48$, seed 42 & 152.0M & 31,375 & 0.0833 & $\mathbf{-7.1}$ & $\mathbf{-7.3}^\dagger$
      & $-5.1$ \\
    & & 62,750 & 0.0803 & $\mathbf{-8.0}$ & $\mathbf{-10.6}$ & $\mathbf{-8.9}$ \\
    & & 125,500 & 0.0798 & $\mathbf{-10.1}^a$ & $\mathbf{-10.9}$ & n/a \\
    $384\times48$, three seeds & 152.0M & 31,375 & 0.0838 & $\mathbf{-6.5}$ & $\mathbf{-6.7}$ & $-4.5$ \\
    & & 62,750 & 0.0819 & $\mathbf{-6.6}^b$ & $\mathbf{-8.8}$ & $\mathbf{-7.1}$ \\
    $384\times96$ & 303.5M & 31,375 & 0.0826 & $\mathbf{-7.8}$ & $\mathbf{-9.1}$ & $\mathbf{-6.7}^\dagger$ \\
    & & 62,750 & 0.0802 & $-8.0$ & $\mathbf{-11.9}$ & n/a \\
    \bottomrule
  \end{tabular}

  \smallskip
  \footnotesize
  $^a$Compared with the three-seed mean of $384\times12$ (0.0888); with seed 42 alone, $-7.3$.
  $^b$Compared with the mean of eight $384\times12$ seeds (0.0877); with seed 42 alone, $-6.2$.
  n/a: the 12-layer model would need more steps than its longest run.
\end{table}

\subsection{Width at 48 layers}
\label{app:width48}
Widths 96, 192, and 768 at 48 layers (10.7M, 39.6M, and 595M parameters) join the $384\times48$
runs above, training at 489 cases to 16,000 and 31,375 steps and at full data to 31,375 and 62,750
steps.
Each width trains at two learning rates, plus a third when the better of two beats the other by
more than 3\%, and at full data only the better rate continues to 62,750 steps.
Each width at its best rate is compared with $384\times48$ at fixed steps and, from the step
times, at fixed compute.

We find no width better or worse than width 384 beyond noise, at either data size, at fixed steps or
at fixed compute (\cref{tab:width48}).
At the last checkpoints, widths 96, 192, and 768 differ from width 384 by $-2.6$, $-2.6$, and $+3.8\%$
at 489 cases and by $+1.0$, $+0.1$, and $+2.5\%$ at 2,011; at fixed compute the changes are $-3.1$
to $+4.3\%$ at 489 cases and $-0.6$ to $+3.8\%$ at 2,011.
With one seed per new run, the 95\% intervals under the pooled seed noise used for depth reach about
7\% either side at 489 cases and 6\% at 2,011.
Under the spreads of three seeds measured at each size (12 layers at 489 cases, 48 layers at 2,011),
each with two degrees of freedom, they widen to 13\% and 9\%; no change is beyond noise under either.

So neither data size places a best width: at 489 cases the narrowest width ties for the lowest
error, and at 2,011 widths 192 and 384 tie for it.
Fitted as at 12 layers, the vertex at 48 layers lies at 16M parameters at 489 cases and 57M at
2,011, but both 90\% intervals reach below the narrowest width, and the one at 2,011 above the
widest.
The slope of $\ln N^*$ in $\ln D$, $+0.92$ (90\% interval $-1.46$ to $+3.23$), therefore cannot tell
a best size that stays flat from one that grows with the data.
Three of the best rates sit at an edge of the rates tried: the highest for $192\times48$ at 489
cases (1.2\% below the next) and for $768\times48$ at full data (0.2\% below the other), and the
lowest for $96\times48$ at full data (2.5\% below the other).
For $768\times48$ the next rate up was 3.9\% worse at 489 cases, where best rates run higher.

\begin{table}[h]
  \centering
  \caption{At 48 layers, no width is better than width 384 beyond noise. Each width's lowest
    $S_\mathrm{flow}$ at its best rate, and its change (\%) from width 384 at fixed steps; none is
    beyond noise (95\%).}
  \label{tab:width48}
  \small
  \begin{tabular}{@{}lrrrrr@{}}
    \toprule
    & & \multicolumn{2}{c}{489 cases} & \multicolumn{2}{c}{2,011 cases} \\
    \cmidrule(lr){3-4}\cmidrule(l){5-6}
    Width $\times$ layers & Parameters & $S_\mathrm{flow}$ & Change & $S_\mathrm{flow}$ & Change \\
    \midrule
    $96\times48$ & 10.7M & 0.1314 & $-2.6$ & 0.0827 & $+1.0$ \\
    $192\times48$ & 39.6M & 0.1314 & $-2.6$ & 0.0819 & $+0.1$ \\
    $384\times48$ & 152.0M & 0.1349 & & 0.0819$^a$ & \\
    $768\times48$ & 595.1M & 0.1401 & $+3.8$ & 0.0839 & $+2.5$ \\
    \bottomrule
  \end{tabular}

  \smallskip
  \footnotesize
  At 31,375 steps for 489 cases and 62,750 for 2,011. $^a$Mean of three seeds.
\end{table}

\subsection{Seed ensembles}
\label{app:ensembles}
\begin{figure}[h]
  \centering
  \includegraphics[width=0.48\linewidth]{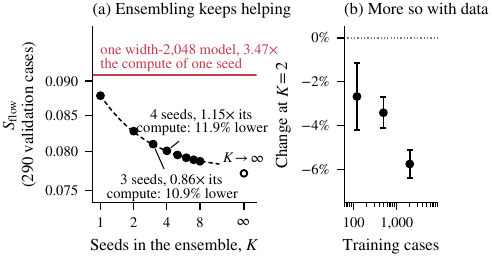}
  \caption{Ensembling seeds keeps lowering the error, more so with more data, and beats width at equal
    compute. Width 384, 125,500 steps per member.}
  \label{fig:ensembles}\label{tab:ensembles}
\end{figure}

Width 384 trained eight seeds at 2,011 cases and three at 119 and 489, each at the grid's rate on one
shared training set, so the seed sets only the initialization, the data order, and the point draws.
$L(K)$ is the mean $S_\mathrm{flow}$ over every subset of $K$ members, each ensemble averaging its
members' predicted fields (\cref{fig:ensembles}).
Per case, the mean squared error of a $K$-member ensemble is exactly the members' mean squared error
divided by $K$ plus the mean over pairs of members of their error product times $(1 - 1/K)$, so the
limit of infinite $K$ follows from the pairs, with no fitted law.
Intervals are 95\%: a bootstrap of the 290 validation cases combined with a leave-one-seed-out
jackknife, so they include seed noise.

At 2,011 cases and fixed steps (125,500 per member), one seed scores 0.0878 on average, and $L(K)$ is 0.0828, 0.0810,
0.0801, and 0.0787 at $K$ = 2, 3, 4, and 8, which is 5.7, 7.8, 8.8, and 10.4\% lower.
As $K$ grows without bound it is 0.0772, 12.1\% lower ($-13.5$ to $-10.7\%$).
The changes at 31,375 and 62,750 steps are within a point of these.
The gain grows with data: two seeds gain 2.7, 3.4, and 5.7\% at 119, 489, and 2,011 cases.
Three-seed ensembles of widths 384, 1,024, and 2,048 at full data also remove 19 to 20\% of the
error on 290 training cases and 5.3 to 7.2\% on the validation cases.

At equal training compute, one width-2,048 step costs 3.47 width-384 steps (\cref{tab:steptimes}),
and $L(3.47)$ comes from $E + A/K$ fitted to the measured $L(K)$: 11.5\% below width 2,048 ($-14.9$
to $-7.9\%$).
Measured ensembles bracket it: three members (0.86 times the compute) are 10.9\% better ($-14.3$ to
$-7.3\%$), and four (1.15 times) are 11.9\% better ($-15.3$ to $-8.3\%$).
Width 2,048 here is the geometric mean of its three seeds at its tuned rate,
$2.8\times10^{-4}$ ($S_\mathrm{flow}$ 0.0909); at its grid rate the ensemble is 13.4\% better.
At the same steps, one width-384 seed is 3.4\% below width 2,048 ($-7.1$ to $+0.5\%$).
At inference, too, 3.47 width-384 models cost about one width-2,048 model, judging by training step
times.

\subsection{Depth and ensembles together}
Averaging the three $384\times48$ seeds' predicted fields at 62,750 steps gives $L(3) = 0.0762$, 7.0\%
below their mean $S_\mathrm{flow}$, and 5.4\% below the three-member ensemble of $384\times12$ at the
same steps (0.0806).
At equal training compute, the three deep members are 2.7\% below 7.47 members of $384\times12$
(0.0783, from $E + A/K$ fitted to the 12-layer $L(K)$ at the same steps).
With three deep members no seed can be left out, so the intervals at three members cover the
cases only: $-7.7$ to $-6.3\%$, $-7.3$ to $-3.3\%$, and $-4.7$ to $-0.6\%$.
Depth and ensembling stack: ensembling two seeds gains 5.2\% at 48 layers and 6.0\% at 12, a
difference of 0.9\% (95\% interval $-0.7$ to $+2.5\%$), within noise.
At 31,375 steps the same ensemble scores 0.0773, 7.7\% below the seeds' mean and 5.3\% below the
12-layer ensemble (0.0817); there the two-seed gains differ by 0.4\%, and the deep members are 2.6\%
lower at equal compute.

\FloatBarrier
\section{Interior points}

\subsection{The case-worth fit and boundary-face targets}
\label{app:points}
For each width $w$ and cut level $P$, $\Delta_{\mathrm{pts}}(w,P)$ is the change in ln error from
cutting each case's interior to $P$ points, $\Delta_{\mathrm{cases}}(w,D')$ the change from dropping
cases to the $D'$ with the same total interior points, and
$r = \Delta_{\mathrm{pts}}/\Delta_{\mathrm{cases}}$.
The pooled $\bar r$ is the inverse-variance mean over the three widths (\cref{tab:bands}).

The model-based fit counts a case holding $n$ interior points as worth
$m(n) = n/(1+(n-1)/n_\mathrm{max})$ independent points, which rises from 1 at $n = 1$ toward
$n_\mathrm{max}$ as $n$ grows.
A cut level $P$ then has the effective number of training cases $D_\mathrm{eff} = 2{,}011\,
\bar m(P)/\bar m(\mathrm{full})$, with $\bar m(P)$ the mean over the training cases of
$m(\min(n_c, P))$, where case $c$ holds $n_c$ interior points.
The fit places each width's nine cut levels (four from the main experiment, five from the extension)
on that width's error curve in $D$ at their $D_\mathrm{eff}$, interpolated in $\ln D$ between the
lattice sizes.
It finds the $n_\mathrm{max}$, searched from 10 points per case upward, that fits them best, per width
and jointly over the three: about 48 (90\% interval 41 to 55) jointly, and 35 to 62 by width.
Models that pool interior points (Transolver, GeoTransolver) and instantaneous flow snapshots were
not tested this way.

Because every boundary face stays, a cut run keeps 1.2 to 34 times the supervised targets of the grid
run with as many interior points.
Its surface errors barely move: at every cut and width, surface pressure, surface velocity, $C_p$,
and wall shear change by $-1.7$ to $+1.8\%$, and the force coefficients by $-7.8$ to $-0.1\%$
(31,375 steps, per field).
A run on one training case scores 10.7 to 11.8 times the full set's error, about the free-stream
error.

Without boundary-face targets, 22 runs of 31,375 steps at widths 64 and 384 repeat the points
experiment's runs with every boundary-face target's loss weight set to zero; the boundary faces stay
as input, so a step costs the same.
They cover full data, pools of 100,000, 20,000, 3,125, 1,000, 320, and 100 interior points per case
at 2,011 cases, and 489, 29, 7, and 1 cases at full points.
The matched pairs give a pooled $\bar r$ (90\% interval) of 0.000 ($-0.017$ to $+0.017$) at
100,000 points per case matched with 29 cases, $+0.006$ ($-0.008$ to $+0.021$) at 20,000 with 7, and
$+0.018$ ($+0.002$ to $+0.035$) at 3,125 with 1, all case-like.
With the targets they are $+0.001$, $+0.001$, and $+0.011$.
At 7 and 1 cases the error is near the free-stream error, which caps the cost of dropping cases
and can only raise $r$; the 100,000-point pair is therefore the clean one.
The cut runs' changes from full points are $+0.0$, $+1.4$, $+4.3$, $+7.4$, $+16.3$, and $+31.9\%$
from 100,000 down to 100 points per case.
The same $n_\mathrm{max}$ fit, on the curve through 1, 7, 29, 489, and 2,011 cases, gives 85 (71 to
101) at width 64 and 171 (142 to 205) at width 384, and 35 (25 to 45) and 62 (49 to 78) with the
targets.
Dropping the targets changes $S_\mathrm{flow}$ by $+7.7\%$ at full data (band $\pm3.3\%$ for the
mean of two widths), $+3.5\%$ at 489 cases (marginal), and $+0.5\%$ at 29 (within noise), and by
$+11.9$ to $+23.7\%$ at the cuts to 1,000 and 100 points per case.
At 7 and 1 cases, where both conditions sit near the free-stream error, it changes $S_\mathrm{flow}$
by $-4.6$ and $-8.3\%$.

\subsection{\drivaerml{}'s volume fields}
\label{app:drsv}
On \drivaerml{}'s volume fields, every boundary face is input and none is a target, so, unlike on
\aerozoo{}, no boundary-face targets stand in for the cut points.
The error is volume pressure's geometric-mean relative $L^2$ error on 48 held-out car cases, at
widths 384 and 1,024; each score uses a fixed draw of 1M interior points per car case.
Every run trains for 125,500 steps (62,750 at 6 and 25 car cases), and each comparison takes each
run's checkpoint with the lowest error on the 35 selection car cases, among the checkpoints common to
all its runs.
The pooled $\bar r$ is over the two widths, from three seeds of each width's full-data run and
repeats of the 2.4M and 20,000 cuts.
At the cuts to 40M, 9.8M, and 2.4M interior points it is 0.020, 0.005, and 0.007 (90\% intervals
$-0.14$ to $0.18$, $-0.05$ to $0.06$, and $-0.03$ to $0.04$).
The $\bar r$ variance adds the noise of a second draw of the 6- and 25-car subsets, which both
widths share; this term's 2 degrees of freedom are not in $t$, and the shared car order makes the
interval a lower bound.
Cut further, width 384 changes by $-4.5\%$ to $-0.5\%$ and width 1,024 by $+1.5\%$ to $+5.4\%$ down
to 100,000 points per case (90\% interval at 100,000: $-1.4\%$ to $+12.7\%$), and at 20,000 the error
rises by 9.8\% at width 384 and 17.3\% at width 1,024.

\subsection{Resolution checks}
\label{app:resolution}
Three checks ask whether cutting interior points costs more where the flow is hardest to resolve.
They use the per-field errors, which split pressure from velocity and the near body from the whole
domain, on the 280 validation cases with a body (the other 10 are ducts).
``Near the body'' means the interior points within one reference length of a body face,
\aerozoo{}'s near field, volume-weighted like the whole-domain error; it covers the flow around the
body as well as its boundary layer.
Intervals are 90\% case-bootstrap intervals (2,000 resamples), which cover the choice of validation
cases but not run noise.
Run noise gives a difference of two 31,375-step runs a standard deviation of about 2.5\% (pressure)
and 1.4\% (velocity).

\paragraph{The error near the body.}
In the points experiment, cutting each case's interior points changes the near-body error by at most
2.2\%, at every width and cut level.
It changes it no more than the whole-domain error over the same cases: their difference lies within
$\pm1.2\%$, and 2 of its 24 intervals exclude zero, one in each direction.
Dropping cases to the same point total raises the error by 20\% to 8.1 times near the body and by
21\% to 12 times over the whole domain, and less near the body in every comparison (by 0.3 to 31\%).

\paragraph{High Reynolds numbers.}
Cases at high Reynolds number have the thinnest boundary layers, so they might lose most from fewer
points.
The slope of each case's change in ln error on $\log_{10}$ Re (46 to 61 body cases per decade, from
$10^3$ to $10^7$) lies between $-0.010$ and $+0.025$ per decade when points are cut.
It has no common sign across widths, and most slopes lie within two run-noise standard deviations of
zero.
The largest, pressure at width 384 and 20,000 points, reverses at width 1,024.
Dropping cases instead gives near-body slopes of $-0.105$ to $+0.005$, so high-Re cases lose, if
anything, a little less.
High-Re cases do not lose more from fewer interior points per case.

\paragraph{Near-body error as data grow.}
In the grid's main runs at widths 192, 384, and 1,024 (125,500 steps), the near-body error falls with
more cases at 76 to 94\% of the whole-domain rate, as slopes of ln error on $\ln D$ over 7 to 2,011
or 119 to 2,011 training cases.
At width 384 over 7 to 2,011 training cases, the slopes are $-0.357$ near the body and $-0.393$ over the
whole domain for pressure, and $-0.194$ and $-0.247$ for velocity.
The difference lies outside run noise, so the model learns the near-body flow from more cases, a
little more slowly.

\FloatBarrier
\section{The law and its tests}
\label{app:law}

\subsection{The final fit}
The fitted law on $S_\mathrm{flow}$ is $E = 0$ (at its lower bound, $10^{-6}$; 90\% interval
$-0.0003$ to $0.0003$), $\alpha = 3.0$ (at its bound; 0.36 to 5.6), $\beta = 0.44$ (0.35 to 0.53),
$A_N = 7.0\times10^{15}$, $A_D = 2.47$, and the steps term $A_S = 6.2\times10^{5}$, $\sigma = 1.89$.
Fixing $E$ at the targets' discretization change (0.0094; \cref{app:budget-errors}) gives
$\beta = 0.46$ and $\alpha = 0$.
The fitted per-run noise is 6.4\%, three times the seed noise of 2.1\%, with no extra noise at short
runs ($h_\mathrm{ckpt} = 0$).
That inflated run noise comes from one checkpoint, width 2,048's continued main run
(\cref{app:failed}): without it, the run noise falls to the seed noise, $\alpha$ to 0, and $\beta$
barely moves, 0.44 (0.36 to 0.53).
A diagnostic fit with a term that grows with epochs gives that term a share of 0.26 (0.10 to 0.48)
of the error at width 512, 7 cases, and 125,500 steps.
Holding out each training-set size in turn picked the form without overfitting or steps terms,
$L = E + A_N N^{-\alpha} + A_D D^{-\beta}$.
The exponents come from that form with its steps term, so that the fit can use the checkpoints at
every step count.

\subsection{The three tests}
Three tests, whose pass rules were fixed on per-field errors before any grid run was scored
(\cref{app:perfield}), ask the law to predict runs that its fit never saw (\cref{tab:verdicts}).
The \emph{data test} fits the grid points with $D \le 489$ and predicts the five lattice points at
2,011 cases.
The \emph{steps test} and the \emph{calibration test} fit the first two waves and predict the three
main runs continued to 251,000 steps and the third wave's 15 grid points.
A test passes when at most one target (or a fifth, if more) falls outside its 90\% interval, and
the law predicts no worse than the best simple baseline (\cref{app:simple}).

\begin{table}[h]
  \centering
  \caption{The three tests fixed before any grid run was scored. The law extrapolates to four times
    the data; at twice the steps it is no better than keeping each run's error, and within its range
    it misses where the data slope bends. Errors: the rms log error, written as
    $100(e^{\mathrm{rms}}-1)\%$.}
  \label{tab:verdicts}
  \small
  \begin{tabular}{@{}lccll@{}}
    \toprule
    Test & \begin{tabular}[b]{@{}c@{}}Outside\\90\%\end{tabular}
      & \begin{tabular}[b]{@{}c@{}}Law's\\error\end{tabular} & Best simple baseline & Result \\
    \midrule
    Data ($4\times$ cases) & 0 of 5 & 13\% & power law in $D$, 15\% & pass \\
    Steps ($2\times$ steps) & 1 of 3 & 48\% & last error kept, 47\% & fail \\
    Calibration & 4 of 15 & 12\% & nearest point, 25\%$^*$ & fail \\
    \bottomrule
    \multicolumn{5}{@{}l@{}}{\footnotesize $^*$Bilinear interpolation, which is not a test baseline, reaches 9.2\%.}
  \end{tabular}
\end{table}

On $S_\mathrm{flow}$ the law passes the data test and fails the other two; per field the data and
calibration verdicts swap (\cref{app:perfield}).
The data test's verdict holds without width 2,048 (0 of 4 outside; law 13\%, power law 17\%).
In the data test the law predicts one error, 0.084, for every width from 192 up at full data, so it
cannot represent the wider models' higher error there: the observed errors are 3\% (width 384) to
11\% (width 2,048) above it, inside its intervals.
Steps add little at full data (\cref{sec:size}), so carrying each run's 125,500-step error forward
is hard to beat, and the law loses to it, with or without width 2,048's continued run.
That run is the steps test's one miss, 98\% above the law, because one validation case fails
(\cref{app:failed}).
The calibration test fails where the data slope bends (\cref{sec:tests}).
Its intervals are tight at 489 to 2,011 cases (about $\pm8\%$ at 991 and 2,011 cases, $\pm10\%$ at
489), and its four misses lie 10 to 11\% below the law: widths 96, 128, and 1,536 at 991 cases and
width 1,536 at 489.
Their subsets are drawn independently, so no one subset's luck explains them.
On the test split, the local data exponents of \cref{sec:tests} are 0.48 (489 to 991 cases) and 0.32
(991 to 2,011).
The law beats the nearest grid point but not bilinear interpolation in $(\ln N, \ln D)$, whose
typical error is 9.2\%.
The verdicts are robust to the noise floor: refitting the data test with run-noise floors from 0 to
2.1\% gives the same verdict.

\subsection{The failed case at width 2,048}
\label{app:failed}
At 251,000 steps, one validation case (a streamlined body) has a velocity error of 72 times its
reference speed, where it was 0.014 at 125,500 steps; the continued main runs at widths 384 and
1,024 score it normally.
Rescoring gives the same error, so the fault lies in the trained weights.
Because $S_\mathrm{flow}$ averages each error over cases arithmetically, this one case makes up 77\%
of the run's mean velocity error and raises its $S_\mathrm{flow}$ by 94\%; without it, the continued
run is 0.1\% above its 125,500-step checkpoint.
It is the steps test's one miss, and without it the test's verdict is the same.

\subsection{The test split}
\label{app:testsplit}
We scored the test split once, after the three tests: each run's final main-run checkpoint and
those of the three continued main runs, on the 515 test cases.
We then refit the law on the test scores of the main runs' final checkpoints, which share one $S$,
so the refit uses the chosen form without its steps term.
The law holds on the test split if its $\alpha$ and $\beta$ there both fall inside their 90\%
intervals from the validation split.
It holds: $\alpha$ is 3 (at its bound; validation interval 0.36 to 5.6) and $\beta$ is 0.49 (0.35 to
0.53), and the floor $E$ is 0.017 ($-0.009$ to $0.043$).
It also holds per field.
Doubling the steps from 125,500 to 251,000 changes the test $S_\mathrm{flow}$ by $+1.0$, $+2.4$ and
$-0.6\%$ at widths 384, 1,024 and 2,048; the case on which the continued width-2,048 run fails is
a validation case.

\subsection{Per-field results}
\label{app:perfield}
\Cref{tab:perfield} gives the main results on the geometric means over cases of the two whole-domain
errors, $\epsp$ and $\epsU$, beside $S_\mathrm{flow}$.
At width 384 and full data these are 0.0246 and 0.0457, with $S_\mathrm{flow}$ 0.0861.
The size results agree.
The law's forms, fit, noise model, and three tests with their pass rules were fixed on these per-field
errors before any grid run was scored; we report them on $S_\mathrm{flow}$.
The tests' verdicts differ: per field the law fails the data test and passes the calibration test,
while on $S_\mathrm{flow}$ it passes the data test and fails the calibration test.
On pressure it loses the data test to a power law in $D$; on velocity all five targets lie above its
intervals, 12 to 19\% above its predictions.
On both, it fails the steps test.

\begin{table}[h]
  \centering
  \caption{The main results per field and on $S_\mathrm{flow}$, at full data unless stated. Changes
    are relative to width 384.}
  \label{tab:perfield}
  \footnotesize
  \begin{tabular}{@{}p{0.28\linewidth}p{0.21\linewidth}p{0.21\linewidth}p{0.21\linewidth}@{}}
    \toprule
    & Pressure & Velocity & $S_\mathrm{flow}$ \\
    \midrule
    Data test (targets outside) & fail (0 of 5) & fail (5 of 5) & pass (0 of 5) \\
    Steps test & fail (0 of 3) & fail (0 of 3) & fail (1 of 3) \\
    Calibration test & pass (0 of 15) & pass (0 of 15) & fail (4 of 15) \\
    Final fit: $\beta$ & 0.51 (0.36 to 0.66) & 0.39 (0.20 to 0.58) & 0.44 (0.35 to 0.53) \\
    Final fit: floor $E$ & 0.011 & 0.027 & 0 \\
    \midrule
    Slope of $\ln N^*$ on $\ln D$ & $-0.04$ ($-0.34$ to $0.18$) & $0.00$ ($-0.31$ to $0.49$) & $-0.21$
      ($-0.80$ to $0.59$) \\
    Three seeds: width 1,024 & $+0.5\%$, within noise & $+0.7\%$, within noise & $+1.7\%$, within noise \\
    Three seeds: width 2,048 & $+1.5\%$, within noise & $+1.9\%$, worse & $+2.4\%$, within noise \\
    \bottomrule
  \end{tabular}

  \medskip
  \begin{tabular}{@{}lrrrrrr@{}}
    \toprule
    Best width at & 7 cases & 29 & 119 & 489 & 991 & 2,011 \\
    \midrule
    Pressure & 384 & 768 & 192 & 384 & 1,536 & 384 \\
    Velocity & 192 & 384 & 192 & 384 & 128 & 384 \\
    $S_\mathrm{flow}$ & 384 & 1,024 & 192 & 192 & 96 & 384 \\
    \bottomrule
  \end{tabular}
\end{table}

\FloatBarrier
\section{Pretraining on \aerozoo{}, fine-tuning on \drivaerml{}}
\label{app:transfer}
The fine-tunes start from main-run final checkpoints of the \aerozoo{} grid: widths 192, 384, 1,024,
and 2,048 on 2,011 cases, and width 384 on 119 and 489 cases (and on 119 at 8,000 steps).
Each trains on \drivaerml{}'s surface pressure with the first 6, 25, or 100 car cases of the
from-scratch grid's training order, so each fine-tune and its from-scratch comparison share a
training set.
A fine-tune runs 16,000 steps at half its width's \aerozoo{} rate, with cooldown checkpoints at 2,000,
4,000, and 8,000 steps.
Every run, from scratch too, is scored on the 48 evaluation cars of \cref{sec:robust} at its
checkpoint with the lowest error on 35 selection cars from the training split, so the comparisons
are at neither fixed steps nor fixed compute.
A fine-tune's step costs 3 to 7 times a from-scratch step, because it reads every boundary face of
the car where the from-scratch model samples 200,000.
Its chosen checkpoint costs 1.1 to 14 times the compared from-scratch one (9 to 28 for the three
longer fine-tunes at 100 car cases), before the pretraining's 119 to 455 \gpuhours{}.

The effective data transferred, $D_T = D_\mathrm{eq} - D_\mathrm{ft}$, is the number of extra car
cases a from-scratch model needs to reach the fine-tune's error, with $D_\mathrm{ft}$ the fine-tune's
car cases.
$D_\mathrm{eq}$ is read off the from-scratch error, piecewise linear in $\ln D$ through 6, 25, 100,
and 400 car cases and pooled over widths 192 to 2,048, and 4,000 parametric draws of the seed noise
give its 90\% intervals.
A fine-tune is better or worse than from scratch if it lies outside
$\pm1.645\sqrt{\sigma_F^2 + \sigma_D^2/n}$ of its from-scratch cell in ln error: 3.5\% at 6 car
cases, 4.0\% at 25, and 5.8\% at 100.
Here $\sigma_F = 0.016$ is the fine-tune noise from the three width-384 seeds, each fine-tuned from
its own pretraining seed, $\sigma_D$ the from-scratch seed noise, and $n$ the cell's seeds.

\begin{figure}[h]
  \centering
  \includegraphics[width=0.48\linewidth]{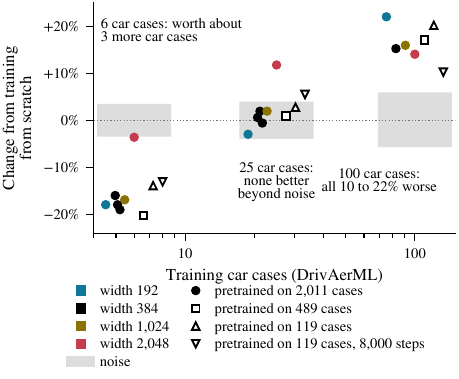}
  \caption{\aerozoo{} pretraining helps \drivaerml{} only at 6 car cases and hurts at 100, at every
    width. Change from training from scratch at the same width; grey: noise band.}
  \label{fig:transfer}
\end{figure}

At 6 car cases every fine-tune is better than from scratch (\cref{fig:transfer}), worth about 3 more
car cases: by 13 to 20\% at widths 192 to 1,024 ($D_T$ 2.1 to 3.8) and by 3.5\% at width 2,048
($D_T$ 0.2).
Part of the gain is \isla{}'s \aerozoo{} configuration itself: trained from scratch on \drivaerml{}
at width 384, it is already 7\% better than the from-scratch grid at 6 car cases (0.151, compared
with 0.162), so measured from it, pretraining is worth 1.1 to 2.8 car cases.
At 25 car cases none of the nine fine-tunes is better beyond noise: seven are within noise ($-2.9$ to
$+2.8\%$), while width 2,048 is 11.8\% worse and the 119-case pretraining's 8,000-step checkpoint
5.6\% worse.
At 100 car cases all seven fine-tunes are worse than from scratch, by 10 to 22\% ($D_T$ $-42$ to
$-21$), and neither more steps nor another rate closes the gap.
Three fine-tunes, rerun about four times longer to 62,750 steps with cooldowns at 16,000 and
31,375 and picked over both runs' checkpoints, change by $-2.0$ to $+1.6\%$ from their 16,000-step
runs.
At width 384, a quarter and twice its \aerozoo{} rate leave the fine-tune 26\% and 18\% worse than
from scratch, compared with 17\% at the default half rate, all within 16,000 steps.

Larger pretrained models are no better.
Over widths 192 to 2,048 at 6 car cases, the slope of ln error on $\ln N$ is $+0.034$ (90\%
interval $+0.004$ to $+0.064$); at 25 and 100 car cases it is inconclusive: $+0.025$ ($-0.005$
to $+0.055$) and, with the 16,000-step runs, $-0.010$ ($-0.040$ to $+0.020$).
Width 2,048's fine-tunes chose their last checkpoint at 6, 25, and 100 car cases, so we reran them
at 6 and 25 car cases at their width's full \aerozoo{} rate for 32,000 steps, with cooldowns at
2,000 to 16,000.
These reruns choose the checkpoints at 4,000 and 8,000 steps, and the gain at 6 car cases grows from
3.5 to 6.7\% ($D_T$ 0.2 to 0.7), still the smallest of any width, while at 25 it is still 11.5\%
worse.
With them, the slope on $\ln N$ at 6 car cases is $+0.028$ ($+0.002$ to $+0.054$).

Pretraining alone gives no usable \drivaerml{} model: without fine-tuning, the 2,011-case checkpoints
score 0.70 to 0.80 on the selection cars, worse with width, while from-scratch models on 6 car cases
reach 0.16.

\Cref{tab:prior} sets these results beside prior work on pretraining, \citet{zhou2026crossdomain}
among it, with the likely reasons for the differences.

\FloatBarrier
\section{Spending a fixed budget in full}
\label{app:budget}

This appendix gives the model of \cref{sec:budget} in full: its derivation, how each term is
calibrated, how the optimum moves with the budget and with the number of training runs on the
dataset, its sensitivity, and the prices with their sources.
Like \cref{sec:budget}, it is exploratory.

\begin{table}[h]
  \centering
  \caption{The model's inputs, calibrated on \aerozoo{} ($M_0 = 6.24$M cells per case, its mean;
    $D_\mathrm{ref} = 2{,}011$; our runs at width 384; \cref{app:budget-costs,app:budget-errors}).}
  \label{tab:budget-inputs}
  \small
  \begin{tabular}{@{}llll@{}}
    \toprule
    Symbol & Meaning & Value & Source \\
    \midrule
    $\varepsilon_{s}$ & surrogate error & 0.0861 & our runs \\
    $\eta$ & data slope, 991 to 2,011 cases & 0.32 & our runs (four widths) \\
    $\varepsilon_{d}$ & discretization error & 0.028 & mesh study \\
    $p_\mathrm{conv}$ & order of convergence & 1 (0.5 to 2) & mesh study \\
    $\gamma$ & solving cost exponent & 1.26 & mesh study \\
    $c_s$; $c_b$, $c_\mathrm{pt}$ & solve; store & \$72; \$0.05, \$0.26 & case logs \\
    $c_t$ & train, one run & \$0.46 & our runs \\
    $h$ & held-out cases & 0.40 per case & splits \\
    $R$ & training runs & 20 (1 to 400) & assumed \\
    \bottomrule
  \end{tabular}
\end{table}

\subsection{The problem and its optimum}
\label{app:budget-derivation}

\Cref{sec:budget} states the problem; the full model replaces its power law in the solving cost by a
cost model and adds the cost of storage.
The cost to solve a usable case of $M$ cells, $c_\mathrm{solve}(M)$, comes from the cost model of
\cref{app:budget-costs}; near $M_0$ it is $c_s(M/M_0)^\gamma$, with $c_s = c_\mathrm{solve}(M_0)$.
Training on a case for $n_\mathrm{ep}$ epochs in one run costs $c_t = n_\mathrm{ep}\,t(N)\,
p_\mathrm{GPU}/3600$, with $t(N)$ the step time in seconds on four GPUs at four cases per step and
$p_\mathrm{GPU}$ the price of a \gpuhour{}.
Validation and test cases are added in \aerozoo{}'s proportions (2,011 : 290 : 515), $h = 0.400$
held-out cases per training case, so the cost per training case is
\begin{equation}
  C(M) = (1 + h)\,c_\mathrm{solve}(M) + c_{st}(M, P_s) + h\,c_{st}(M, M) + R\,c_t,
\end{equation}
and a budget of $B$ dollars buys $D = B/C(M)$ training cases.
Storing a case of $M$ cells at $P_s$ interior points costs
\begin{equation}
  c_{st}(M, P_s) = c_b\Bigl(\frac{M}{M_0}\Bigr)^{2/3} + c_\mathrm{pt}\,\frac{P_s}{M_0},
\end{equation}
where $c_b$ is the cost of storing a case's boundary faces on the calibration mesh, whose number grows
as $M^{2/3}$ under uniform refinement, and $c_\mathrm{pt}$ the cost of storing $M_0$ interior points
(\cref{app:budget-costs}).
Every boundary face is stored, because the model takes the faces as input and as targets.
Validation and test cases, scored on every point, are stored in full, at $c_{st}(M, M)$.
Training reads $P_\mathrm{train}$ interior points per case: it draws 200,000 per case and step from the
stored pool, tiling small pools, so its cost does not depend on $P_s$, nor, as long as
$P_s \ge P_\mathrm{train}$, does the error.
Since storage only grows with $P_s$, the storage optimum is the corner $P_s = P_\mathrm{train}$: store
what training reads.
The study fixes $N$ at 38M (width 384 at 12 layers), $n_\mathrm{ep}$ at 250, and $P_\mathrm{train}$
at 20,000 (\cref{sec:size,sec:points}), so training costs a fixed amount per training case, and for a
given $M$ the budget fixes $D = B/C(M)$.

\paragraph{The optimum condition.}
Write $\eta = -d\ln\varepsilon_{\mathrm{surr}}/d\ln D$ for the local data slope,
$q = p_\mathrm{conv}/3$ for the discretization exponent
($\varepsilon_{\mathrm{disc}}\propto M^{-q}$, with $p_\mathrm{conv}$ the order of convergence in
the cell size, which scales as $M^{-1/3}$), and $\gamma_\mathrm{eff} = d\ln C/d\ln M$ for the
effective cost exponent of a whole training case.
Along the budget, $d\ln D/d\ln M = -\gamma_\mathrm{eff}$, so
$d\varepsilon_{\mathrm{surr}}^2/d\ln M = 2\eta\gamma_\mathrm{eff}\,\varepsilon_{\mathrm{surr}}^2$
while $d\varepsilon_{\mathrm{disc}}^2/d\ln M = -2q\,\varepsilon_{\mathrm{disc}}^2$, and setting
$d\varepsilon_{\mathrm{tot}}^2/d\ln M = 0$ gives
\begin{equation}
  \frac{\varepsilon_{\mathrm{disc}}^2}{\varepsilon_{\mathrm{surr}}^2} = \frac{\eta\gamma_\mathrm{eff}}{q}.
\end{equation}
At the optimum, a last dollar spent on more cases or on a finer mesh lowers the error by the same
amount.
Solving is the only part of $C(M)$ that grows faster than $M$, so $\gamma_\mathrm{eff}$ lies below
solving's local exponent at $M_\mathrm{opt}$ (1.27 at the CPU optimum), and well below it when
training or storage is a large share of a case's cost.
Training does not depend on $M$, because it reads a fixed number of interior points per case,
so $\gamma_\mathrm{eff}$ falls as $R$ raises training's share of the budget,
$f_\mathrm{train} = R\,D_\mathrm{opt}\,c_t/B = R\,c_t/C(M_\mathrm{opt})$.
At \$10M, $\gamma_\mathrm{eff}$ is 1.26, 1.17, and 0.55 at $R = 1$, 20, and 400 on CPUs, and 1.28, 1.08, and 0.34 on
GPUs at 2,000 cores per GPU (\cref{tab:budget-runs}).

With training and storage negligible ($\gamma_\mathrm{eff} = \gamma$) and pure power laws
$\varepsilon_{\mathrm{surr}} = \varepsilon_{s}\,(D/D_\mathrm{ref})^{-\eta}$ and
$\varepsilon_{\mathrm{disc}} = \varepsilon_{d}\,(M/M_0)^{-q}$, where $\varepsilon_{s}$ is the
surrogate's error at $D_\mathrm{ref} = 2{,}011$ training cases and $\varepsilon_{d}$ the
discretization error on the calibration mesh $M_0$, the condition has the closed form of
\cref{sec:budget},
\begin{equation}
  M_\mathrm{opt} = M_0\Bigl[\frac{q}{\eta\gamma}
    \Bigl(\frac{\varepsilon_{d}}{\varepsilon_{s}}\Bigr)^{2}\Bigr]^{\frac{1}{2(q + \eta\gamma)}}
    \Bigl(\frac{B}{(1 + h)\,c_s D_\mathrm{ref}}\Bigr)^{\frac{\eta}{q + \eta\gamma}}, \qquad
  D_\mathrm{solve} = \frac{B}{(1 + h)\,c_s}\Bigl(\frac{M_\mathrm{opt}}{M_0}\Bigr)^{-\gamma},
\end{equation}
where $D_\mathrm{solve}$ counts the cost of solving alone; \cref{sec:budget} takes $D_\mathrm{opt} =
B/C(M_\mathrm{opt})$ (see below).
In the closed form, budget and solver enter only through $B/c_s$, so a cheaper solver acts like a
larger budget.
The discretization share of the squared error,
$\varepsilon_{\mathrm{disc}}^2/\varepsilon_{\mathrm{tot}}^2 = \eta\gamma/(q + \eta\gamma)$, is
then the same at every budget, and
\begin{equation}
  M_\mathrm{opt} \propto B^{\,\eta/(q + \eta\gamma)}, \qquad
  D_\mathrm{solve} \propto B^{\,q/(q + \eta\gamma)}, \qquad
  \varepsilon_{\mathrm{tot}}(M_\mathrm{opt}) \propto B^{-\eta q/(q + \eta\gamma)}.
\end{equation}
With $\eta = 0.32$, $\gamma = 1.27$ (its local value at the \$10M optimum), and $q = 0.33$,
$\eta\gamma/q = 1.22$, so at the closed form's optimum the discretization error is 1.10 times the
surrogate's and 55\% of the squared error.
The optimum then scales as $M_\mathrm{opt}\propto B^{0.43}$, $D_\mathrm{solve}\propto B^{0.45}$,
and $\varepsilon_{\mathrm{tot}}\propto B^{-0.144}$.
The full model's numerical optimum gives $M_\mathrm{opt}\propto B^{0.41}$ and
$D_\mathrm{opt}\propto B^{0.50}$ from \$1M to \$1B: since solving a case costs about $M^{1.26}$, about
half of each tenfold increase in budget (in log terms) goes to more cases and half to finer meshes.

A reader who weights several fields $f$ separately, minimizing $\sum_f \ln\varepsilon_{\mathrm{tot},f}$,
gets the condition
$\sum_f (\eta_f\gamma_\mathrm{eff}\,\varepsilon_{\mathrm{surr},f}^2 - q\,\varepsilon_{\mathrm{disc},f}^2)
/\varepsilon_{\mathrm{tot},f}^2 = 0$: one mesh then serves fields that would each choose their own.

\begin{figure}[h]
  \centering
  \includegraphics[width=0.48\linewidth]{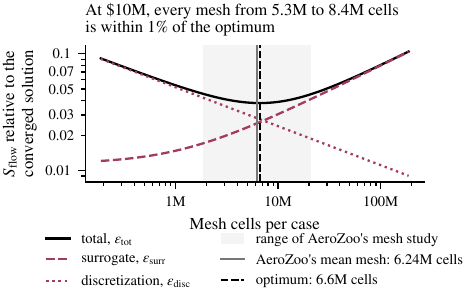}
  \caption{The budget optimum is shallow (\$10M, $R = 20$).}
  \label{fig:isobudget}
\end{figure}

The optimum is shallow (\cref{fig:isobudget}): at \$10M, \aerozoo{}'s own mesh of 6.24M cells per
case buys 90,600 training cases and an error of 0.0379, within 0.05\% of the optimum, and any mesh
from 5.3M to 8.4M cells per case is within 1\%.

The closed form makes three approximations.
First, the quadrature sum is applied to $S_\mathrm{flow}$, a geometric mean of four means over cases,
rather than metric by metric and case by case.
Second, it neglects training and storage ($\gamma_\mathrm{eff} = \gamma$), which the full model
includes (7.7\% and 0.15\% of the budget at \$10M with $R = 20$).
Finally, $\varepsilon_{d}$ is calibrated on the 8 cases of \aerozoo{}'s mesh study rather than on the
validation cases.
The second approximation loses accuracy as $R$ grows (\cref{tab:budget-closed}), although two effects
partly cancel: a lower $\gamma_\mathrm{eff}$ favors finer meshes, but fewer cases raise the
surrogate's error.
Counting solving alone, $D_\mathrm{solve}$ overstates the training cases by 11\% (CPU) and 25\% (GPU)
at $R = 20$, so \cref{sec:budget} takes $D_\mathrm{opt} = B/C(M_\mathrm{opt})$ at the closed form's
$M_\mathrm{opt}$.

\begin{table}[h]
  \centering
  \caption{The closed form compared with the full model's optimum at \$10M. GPU: 2,000 CPU cores per
    GPU.}
  \label{tab:budget-closed}
  \small
  \begin{tabular}{@{}lrrr@{}}
    \toprule
    Solver & $R$ & $M_\mathrm{opt}$, closed form vs.\ full & $B/C(M_\mathrm{opt})$ vs.\ full $D_\mathrm{opt}$ \\
    \midrule
    CPU & 20 & $-1.6\%$ & $+1.8\%$ \\
    & 400 & $-17.9\%$ & $+10.5\%$ \\
    GPU & 20 & $-1.1\%$ & $+1.1\%$ \\
    & 400 & $-24.6\%$ & $+8.8\%$ \\
    \bottomrule
  \end{tabular}
\end{table}

\begin{figure}[h]
  \centering
  \includegraphics[width=\linewidth]{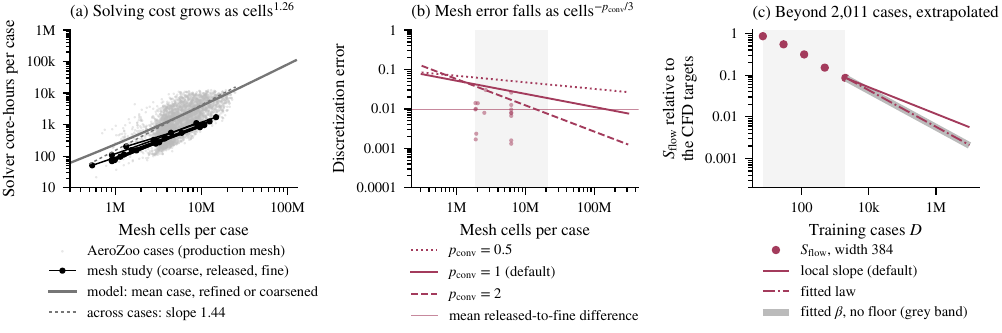}
  \caption{The budget model's three calibrations on \aerozoo{}: the cost of solving a case (a), the
    targets' discretization error (b), and the surrogate's error (c).}
  \label{fig:calibration}
\end{figure}

\subsection{Costs}
\label{app:budget-costs}

\paragraph{Solving a case.}
\aerozoo{}'s 3,816 completed solves (of 4,362 attempted) cost 2,132 CPU core-hours each on average
(median 1,172; solver seconds times MPI ranks) at 6.24M cells, 8.1M core-hours in all.
Across cases, cost grows as cells$^{1.44}$ (90\% bootstrap interval 1.40 to 1.48): cost per time
step as cells$^{1.04}$ (1.01 to 1.08), and the number of time steps as cells$^{0.40}$.
This slope mixes geometry, Reynolds number, and mesh size, so it is not the cost of refining one
case.
From first principles, cost is cells times time steps times work per cell and step.
\aerozoo{}'s recipe (OpenFOAM, second-order backward time stepping, Courant limit 10) caps the time
step at 0.005 convective times over a 95-convective-time run, so a case takes at least 19,002 steps.
Where the cap binds, refining the mesh leaves the step count unchanged, and cost grows as
cells$^\kappa$, with the exponent $\kappa$ near 1 for a multigrid pressure solve.
Where the Courant limit binds, the step shrinks with the cell size: steps grow as $M^{1/3}$ and cost
as $M^{\kappa + 1/3}$.
Half of \aerozoo{}'s cases (50\%) are at the cap; the rest are bound by the Courant limit and make up
71\% of the cost.

\aerozoo{}'s mesh study measures the exponent within a case: 9 cases solved on meshes 1.5 times
coarser per direction and as released, 8 of them also on a mesh 1.5 times finer.
All took 19,002 to 19,574 steps, at the cap, because they were drawn from the cheaper cases, and
cost grew as cells$^{1.03}$ (90\% case-bootstrap interval 0.99 to 1.06), as $\kappa = 1$ predicts.
The cost model joins the two measurements: each \aerozoo{} case keeps its measured cost, scaled by
$(M/M_0)^\kappa$ with $\kappa = 1.03$ and by its step count
$\max[\text{cap}, s_i (M/M_0)^{1/3}]/s_i$, where $s_i$ is the number of steps its Courant limit alone
would need.
For the capped cases $s_i$ is hidden below the cap, so it is drawn from a normal distribution in
$\ln s$ fitted to all cases with the cap as a censoring point (median 19,566 steps, standard
deviation 1.02 in $\ln s$).
The mean cost then grows locally as $M^{1.26}$ at $M_0$, so $\gamma = 1.26$ (\cref{fig:calibration}a).

Not every solve yields a usable case.
Of the 3,816 completed solves, 2,817 have a stable time mean, a yield of 0.74, so a usable case
costs 2,888 core-hours at $M_0$.
This is a lower bound: it counts the unstable solves but not the 338 timed-out and 208 failed ones,
whose cost was not recorded.
At \$0.025 per CPU core-hour, a usable case costs $c_s = \$72.2$ at $M_0$.
A GPU solver is costed at our central estimate of 2,000 CPU cores per GB300 GPU, or 1.44 \gpuhours{} and
\$10.1 per usable case, inside the published range of about 500 to 16,000 cores per GPU
(\cref{tab:budget-prices}).

\paragraph{Storage.}
\aerozoo{} stores 62 bytes per mesh cell on average (388 MB per case).
Across its 3,816 completed cases, a fit through the mean case gives 52.2 stored bytes per interior
point plus 90.5 per boundary face ($R^2 = 0.9995$), and our interior-points study's copies of the
training cases hold about 52 bytes per interior point.
A case of $M_0$ cells thus holds 326 MB of interior points and 62 MB in its 689,000 boundary faces (the mean over completed cases; 630,000 over the training split);
cut to 20,000 interior points, it holds 63 MB.
Under uniform refinement the boundary faces grow as $M^{2/3}$, and within a case of \aerozoo{}'s mesh
study the body faces grow as cells$^{0.71}$; across cases there is no such relation (slope $-0.06$),
since the body and the domain vary.
Kept for 36 months at \$0.022 per GB-month, a case's boundary faces on the calibration mesh cost
$c_b = \$0.049$ and its $M_0$ interior points $c_\mathrm{pt} = \$0.26$; every cell of a case costs
\$0.31.

By default, storing the \$10M dataset costs \$15.4k, 0.15\% of the budget.
Storing every cell instead keeps the full solutions for later models, as insurance that costs at
most 3.1\% of the training cases and 0.9\% in error with the fastest GPU solver, and under 1\% of each
otherwise (\cref{tab:budget-sens}).
Cutting the held-out cases too saves little more, 0.062\% to 0.83\% of the budget instead of
0.15\% to 3.0\%, and would score them on a random subsample, whose noise our records cannot estimate.
Once cut, a case's storage is mostly its boundary faces, so $P_\mathrm{train} = 3{,}125$ changes none
of the reported digits (\cref{tab:budget-sens}).
Cutting also lightens reads: training reads four cases per 0.94-second step, 1.7 GB/s per node
from full cases at the \$10M optimum's mesh and 281 MB/s from cut ones.

\paragraph{Training.}
With the step time measured at width 384 on one node of four GPUs (\cref{tab:steptimes}), one run of
training on a case costs 250 epochs $\times$ 0.94 seconds per step $\times$ 4 GPUs / 4 cases per
step / 3,600 seconds per hour, or 0.065 \gpuhours{}, so $c_t = \$0.46$ per run: 158 times less than $c_s$, and 171 times less
than solving a case at the \$10M optimum's 6.6M cells (\$77.9).
The default 20 runs cost \$9.14 per training case, 8.5 times less than that solve.
These 250 epochs are enough, and probably more than a large dataset needs: at 2,011 cases the best
checkpoint comes at a median of 187 epochs and is matched within 2\% by 125, and doubling the steps
there barely changes the error, apart from one failed case (\cref{app:failed}).

\subsection{Errors}
\label{app:budget-errors}

\paragraph{The surrogate's error relative to its targets.}
At width 384 and 2,011 cases the surrogate scores $S_\mathrm{flow} = 0.0861$, and 0.1515 at 489 cases,
so width 384's error falls as $D^{-0.40}$ from 489 to 2,011 cases.
Across the seven widths run at both sizes the slopes are 0.32 to 0.49, width 384's the fifth from the
lowest.
The decline slows toward full data: from 991 to 2,011 cases, over the four widths with 991-case runs,
the slope is 0.32 (\cref{sec:tests}).
Since no run has more than 2,011 cases, we use three extrapolations (\cref{fig:calibration}c):
\begin{itemize}[leftmargin=*,itemsep=1pt,topsep=2pt]
  \item \emph{local slope (the default):}
    $\varepsilon_{\mathrm{surr}} = \varepsilon_{s}\,(D/D_\mathrm{ref})^{-\eta}$ with
    $\varepsilon_{s} = 0.0861$, $D_\mathrm{ref} = 2{,}011$, and $\eta = 0.32$, so the error keeps
    falling as it did at the top of the measured range (width 384's 0.40 from 489 to 2,011 cases is a
    row of \cref{tab:budget-sens});
  \item \emph{fitted law:} the final fit (\cref{sec:fit}), evaluated at width 384 and 250 epochs with
    its own fitted amplitudes; its floor $E$ is zero on $S_\mathrm{flow}$, so this scenario follows the
    law's $\beta$ without saturating, from the law's error at 2,011 cases (0.0882) instead of
    the observed 0.0861;
  \item \emph{fitted $\beta$, no floor:}
    $\varepsilon_{\mathrm{surr}} = \varepsilon_{s}\,(D/D_\mathrm{ref})^{-\beta}$ with $\beta = 0.44$, the
    most optimistic of the three.
\end{itemize}

\paragraph{The targets' discretization error.}
Over the 8 cases with both meshes, \aerozoo{}'s targets change on average from the released mesh
to the 1.5-times finer one by 0.0136 in $\epsU$, 0.0255 in $\varepsilon_U^{\mathrm{near}}$, 0.0027 in
$\epsp$, and 0.0082 in $\varepsilon_p^{\mathrm{near}}$.
Divided by the validation split's free-stream means and combined as $S_\mathrm{flow}$ is, that is
$d_{RG} = 0.0094$ (R for the released mesh, G for the finer one).
If the error falls as $\Delta x^{p_\mathrm{conv}}$ in the cell size $\Delta x$, the released mesh's error is
$d_{RG}/(1 - r_\mathrm{ref}^{-p_\mathrm{conv}})$ with the refinement ratio $r_\mathrm{ref} = 1.5$: 3.0 times $d_{RG}$ at
$p_\mathrm{conv} = 1$, 1.8 times at 2, and 5.4 times at 0.5.
For the force, \aerozoo{}'s Richardson-extrapolated errors are 1.5 to 3.4 times the refinement
change, and where the three meshes converge monotonically (5 cases), the observed order is 0.9 to 2.7
(median 1.9).
The fields give lower orders: the ratio of the coarse-to-released and released-to-fine differences gives
$p_\mathrm{conv} = 0.84$, 0.71, 0.45, and 0.38 for the four errors in turn, and 0.59 for
$S_\mathrm{flow}$ (90\% case-bootstrap interval 0.27 to 1.05), the mean of the four since
$S_\mathrm{flow}$ is a geometric mean.
These orders are biased low by error sources that do not shrink with the mesh, such as moving
one mesh's solution to another's points and the finite averaging window.
We therefore take $p_\mathrm{conv} = 1$, with 0.5 and 2 as the range, so that
$\varepsilon_{\mathrm{disc}} = \varepsilon_{d}\,(M/M_0)^{-q}$ with
$\varepsilon_{d} = d_{RG}/(1 - 1.5^{-p_\mathrm{conv}}) = 0.028$ on the released meshes and
$q = p_\mathrm{conv}/3$ (\cref{fig:calibration}b).
The mesh study spans about 1.9M to 21M cells per case (1.5 times per direction each way).

\paragraph{Combining the two errors.}
The surrogate learns the discretized solution, so its error relative to the converged solution is its
error relative to the targets plus the targets' own error.
We add them in quadrature, which assumes they are uncorrelated: the surrogate's errors come from the
cases it has not seen, and the discretization error from the mesh.
Adding them linearly, the worst case for correlated errors, moves the optimum little
(\cref{tab:budget-sens}).

\subsection{How the optimum moves with the budget}

\begin{figure}[h]
  \centering
  \includegraphics[width=\linewidth]{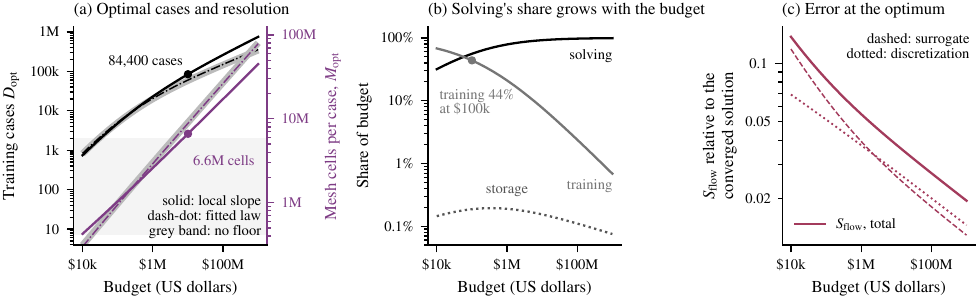}
  \caption{The optimum by budget ($R = 20$): cases and mesh, budget shares, and errors.}
  \label{fig:budget-sweep}
\end{figure}

As the budget grows, training's share falls, because the optimal mesh refines, so each case costs
more to solve but the same to train on (\cref{fig:budget-sweep}); at \$100k and below it takes about
44\% of the budget or more.
At \$100k and below, the optimum also coarsens the mesh below the mesh study's coarsest (about 1.9M
cells per case).
There the model extrapolates the discretization error, and a real mesh cannot coarsen far without
losing the body's geometry and its wall layers, so the optimum means ``use the coarsest mesh
that still resolves the body''.

\subsection{Training runs per dataset}
\label{app:budget-runs}

\begin{table}[h]
  \centering
  \caption{The \$10M optimum vs.\ the number of training runs $R$ on the dataset, on CPUs and on GPU
    solvers at our central estimate and the highest published speed; $\gamma_\mathrm{eff}$: the
    effective cost exponent.}
  \label{tab:budget-runs}
  \small
  \begin{tabular}{@{}lrrrrrrrr@{}}
    \toprule
    Solver & $R$ & $M_\mathrm{opt}$, cells & $D_\mathrm{opt}$ & Solving & Training & Storage & Error
      & $\gamma_\mathrm{eff}$ \\
    \midrule
    CPU & 1 & 6.5M & 93,200 & 99.4\% & 0.43\% & 0.17\% & 0.0375 & 1.26 \\
    & 20 & 6.6M & 84,400 & 92.1\% & 7.7\% & 0.15\% & 0.0379 & 1.17 \\
    & 400 & 8.0M & 31,200 & 42.9\% & 57.0\% & 0.067\% & 0.0442 & 0.55 \\
    \midrule
    GPU, 2,000 cores per GPU & 1 & 14.9M & 227,000 & 98.1\% & 1.0\% & 0.84\% & 0.0283 & 1.28 \\
    & 20 & 15.5M & 182,000 & 82.7\% & 16.6\% & 0.70\% & 0.0291 & 1.08 \\
    & 400 & 20.3M & 40,300 & 26.2\% & 73.6\% & 0.20\% & 0.0381 & 0.34 \\
    \midrule
    GPU, 16,000 cores per GPU & 1 & 35.4M & 553,000 & 93.0\% & 2.5\% & 4.4\% & 0.0213 & 1.27 \\
    & 20 & 38.5M & 347,000 & 65.3\% & 31.7\% & 3.0\% & 0.0226 & 0.90 \\
    & 400 & 55.1M & 46,700 & 14.2\% & 85.2\% & 0.56\% & 0.0343 & 0.19 \\
    \bottomrule
  \end{tabular}
\end{table}

With more runs, training takes more of the budget, so the optimum buys fewer cases on finer meshes;
because the optimum is shallow, one model's error moves little up to $R = 20$
(\cref{tab:budget-runs}).

\subsection{Sensitivity at \$10M}
\label{app:budget-sens}

\begin{table}[h]
  \centering
  \caption{The \$10M optimum under other assumptions ($R = 20$). Errors are $S_\mathrm{flow}$
    relative to the converged solution; GPU cores per GPU as in \cref{tab:budget-prices}.}
  \label{tab:budget-sens}
  \small
  \begin{tabular}{@{}lrrrrrr@{}}
    \toprule
    Scenario & $M_\mathrm{opt}$, cells & $D_\mathrm{opt}$ & Solving & Training & Storage & Error \\
    \midrule
    Default & 6.6M & 84,400 & 92.1\% & 7.7\% & 0.15\% & 0.0379 \\
    Data: fitted law, with floor $E$ & 8.8M & 60,100 & 94.4\% & 5.5\% & 0.14\% & 0.0320 \\
    Data: fitted $\beta$, no floor & 9.1M & 58,300 & 94.5\% & 5.3\% & 0.14\% & 0.0317 \\
    Data: test split's floor $E = 0.017$ added & 8.0M & 67,800 & 93.7\% & 6.2\% & 0.15\% & 0.0397 \\
    Data: slope $\eta = 0.40$ (width 384, 489 to 2,011 cases) & 8.2M & 65,500 & 93.9\% & 6.0\% & 0.14\% & 0.0334 \\
    $p_\mathrm{conv} = 0.5$ & 10.2M & 50,500 & 95.3\% & 4.6\% & 0.13\% & 0.0562 \\
    $p_\mathrm{conv} = 2$ & 5.6M & 102,000 & 90.5\% & 9.3\% & 0.16\% & 0.0305 \\
    Cost $\propto M$ (step cap always binds) & 8.0M & 72,100 & 93.3\% & 6.6\% & 0.15\% & 0.0377 \\
    Cost $\propto M^{4/3}$ (Courant limit always binds) & 6.4M & 87,700 & 91.8\% & 8.0\% & 0.16\% & 0.0379 \\
    Cost $\propto M^{1.44}$ (slope across cases) & 6.1M & 93,300 & 91.3\% & 8.5\% & 0.16\% & 0.0379 \\
    CPU price low (spot) & 9.8M & 123,000 & 88.5\% & 11.2\% & 0.32\% & 0.0334 \\
    On-demand prices (CPU and GPU) & 5.5M & 62,600 & 86.8\% & 13.1\% & 0.098\% & 0.0410 \\
    GPU price high, CPU central & 6.8M & 75,100 & 84.2\% & 15.7\% & 0.14\% & 0.0385 \\
    60 epochs & 6.5M & 91,300 & 97.8\% & 2.0\% & 0.16\% & 0.0376 \\
    500 epochs & 6.7M & 77,000 & 85.8\% & 14.1\% & 0.14\% & 0.0384 \\
    $N^*\propto D^{0.5}$ above 2,011 cases & 6.8M & 79,400 & 89.1\% & 10.8\% & 0.15\% & 0.0381 \\
    No yield loss (every solve usable) & 7.6M & 95,800 & 91.1\% & 8.7\% & 0.20\% & 0.0364 \\
    Errors added linearly & 6.2M & 91,400 & 91.5\% & 8.4\% & 0.16\% & 0.0536 \\
    Fixed held-out set of 805 cases & 7.6M & 97,400 & 91.0\% & 8.9\% & 0.059\% & 0.0362 \\
    $P_\mathrm{train} = 3{,}125$ interior points per training case & 6.6M & 84,400 & 92.1\% & 7.7\% & 0.15\% & 0.0379 \\
    Held-out cases also stored at 20,000 points & 6.6M & 84,500 & 92.2\% & 7.7\% & 0.062\% & 0.0379 \\
    Every cell of every case stored & 6.6M & 84,300 & 91.9\% & 7.7\% & 0.38\% & 0.0379 \\
    \midrule
    GPU solver, 500 cores per GPU (low) & 8.5M & 107,000 & 90.0\% & 9.8\% & 0.24\% & 0.0350 \\
    GPU solver, 2,000 cores per GPU (central) & 15.5M & 182,000 & 82.7\% & 16.6\% & 0.70\% & 0.0291 \\
    GPU solver, 2,000 cores per GPU, $\eta = 0.40$ & 20.5M & 133,000 & 87.2\% & 12.1\% & 0.65\% & 0.0249 \\
    GPU solver, 2,000 cores per GPU, every cell stored & 15.4M & 180,000 & 81.7\% & 16.5\% & 1.8\% & 0.0292 \\
    GPU solver, 16,000 cores per GPU, every cell stored & 37.5M & 336,000 & 61.2\% & 30.7\% & 8.1\% & 0.0228 \\
    \bottomrule
  \end{tabular}
\end{table}

The floor row tests a floor on the surrogate's error, which no run beyond 2,011 cases can rule
out: it adds the test split's fitted $E = 0.017$ to a decay $\varepsilon_{\mathrm{surr}} = E + (\varepsilon_s -
E)(D/D_\mathrm{ref})^{-0.47}$ through the errors at 489 and 2,011 cases.
Near the floor each added case gains less (local slope 0.21 at its optimum), so the optimum buys 20\%
fewer cases on 20\% finer meshes than the default, and the error rises 5\%.
The $\eta = 0.40$ row uses width 384's slope from 489 to 2,011 cases in place of the default 0.32,
measured from 991 to 2,011 cases (\cref{sec:tests}).
Since the optimum's discretization share $\eta\gamma/(q + \eta\gamma)$ rises with $\eta$, the
optimum buys 22\% fewer cases on 24\% finer meshes, and the error falls 12\% (with the GPU solver at
2,000 cores per GPU, 27\% fewer cases, 32\% finer, and 15\%).

Because training enters the cost per case only as $R\,c_t$, the optimum for a 48-layer model needs no
rerun of the budget model: a surrogate that costs $k$ times as much to train, with the same
$\varepsilon_s$ and $\eta$, has the 12-layer optimum at $kR$ runs.
Width 384 at 48 layers takes $k = 2.49$ times the step time of width 384 at 12 layers (2.339 and 0.94
seconds; \cref{tab:steptimes}), so at $R = 20$ it has the optimum of $R = 50$ (\cref{fig:runs}).
Training then takes 17\% of \$10M with the CPU solver and 32\% with the GPU solver at 2,000 cores
per GPU, for 73,800 and 140,000 training cases of 6.8M and 16.3M cells, at 1.7\% and 3.6\% more
error from the cost alone.
The deeper model's lower $\varepsilon_s$ works the other way: at the closed-form optimum $\varepsilon_\mathrm{tot}$
scales as $\varepsilon_s^{q/(q + \eta\gamma)} = \varepsilon_s^{0.45}$, so 7.3\% less surrogate
error at full data (0.0798 in place of 0.0861, the seed-42 runs) lowers the total error by about 3.4\%.

A budget of 1M \gpuhours{} (\$7M at \$7 per \gpuhour{}) buys 97,900 cases of 5.7M cells solved on
CPUs (69,900 for training) and 91,300 \gpuhours{} of training over the 20 runs.
With a GPU solver at 2,000 CPU cores per GPU, 800,000 \gpuhours{} go to solving 207,000 cases (148,000
for training) of 13.5M cells, and 193,000 to training (19\%).

At the \$10M optimum the targets' discretization error is 53\% of the squared error, compared with 10\% for
the best model of the study at 2,011 cases: scaling the data up makes mesh accuracy part of the
problem.

\begin{table}[h!]
  \centering
  \caption{Prices, with the central value and the range used in \cref{tab:budget-sens}. Prices were
    read from 2026-11-20 to 2026-12-04; the CPU and storage prices from AWS, Azure, and Google's own
    price lists on 2026-12-04.}
  \label{tab:budget-prices}
  \small
  \begin{tabular}{@{}p{0.2\linewidth}>{\raggedright\arraybackslash}p{0.12\linewidth}p{0.6\linewidth}@{}}
    \toprule
    Quantity & Value & Source \\
    \midrule
    \gpuhour{} & \$7 (4.5 to 16) & getdeploying.com (reserved median \$6.84, on-demand median
      \$18.00); gpurentals.ai (rack terms of one to five years \$4.34 to 8.74, on demand \$15.01 to
      18.00); computecensus.com (on-demand median \$18.00). Central: committed; high: on demand. \\
    CPU core-hour, cloud HPC instance & \$0.025 (0.01 to 0.04) & On demand: AWS hpc7a.96xlarge \$7.20 per
      hour for 192 cores (\$0.0375), hpc8a.96xlarge \$7.92 (\$0.041), and Azure HB176rs\_v4 \$7.20 for
      176 cores (\$0.041); GCP h4d \$0.041. Azure HB176rs\_v4 reserved for one, three, and five years:
      \$0.031, 0.020, and 0.014. Spot: Azure HB368rs\_v5 \$3.66 for 368 cores (\$0.010), HB176rs\_v4
      \$0.0076. AWS's and Azure's own price lists (US East, Linux). Central: committed; low: spot; high:
      on demand. \\
    CPU cores one GB300 replaces in a URANS finite-volume solve & 2,000 (500 to 16,000) & Central estimate
      inside the published range. Ansys's Fluent GPU FAQ: an H100 5 times faster than 128 cores, about
      640 cores per GPU, and 200 to 500+ in general. SPUMA, a GPU port of OpenFOAM (arXiv 2512.22215):
      about 10M cells per GPU compared with 10,000 to 20,000 per core, 500 to 1,000 by cells per device (200
      to 300 per A100 measured in speed). Honda at GTC 2026, as reported by AutocarPro: 34 times faster
      on 4 GB200 GPUs than on 1,920 CPU cores, about 16,000 per GPU; vendor-reported, the upper end. No
      CFD benchmark on GB300 was found, and its double-precision rate (about 1.3 TFLOPS) may slow a
      double-precision solver like \aerozoo{}'s. \\
    Object storage, GB-month & \$0.022 (0.018 to 0.026) & AWS S3 Standard \$0.023, 0.022, and 0.021 by
      tier (US East, N. Virginia); Azure Blob Hot LRS \$0.0208 to 0.0191 by tier (East US); GCS Standard
      \$0.020 per GiB-month (\$0.000027397 per GiB-hour), from each provider's own price list; OCI
      \$0.0255 (finout.io). \\
    \bottomrule
  \end{tabular}
\end{table}

\paragraph{Limits.}
The model uses one dataset and one model family.
It assumes that more cases come from the same distribution of geometries and flow conditions, and
that the surrogate's error relative to its targets does not depend on the mesh; neither is tested.
The converged solution is that of \aerozoo{}'s URANS model equations, with its turbulence model and
wall treatment; the turbulence model's own error does not shrink with the mesh, is not counted, and
may exceed both errors modeled here.
Refining a mesh with wall functions also moves $y^+$, so convergence need not be monotone.
The discretization model is calibrated on one mesh study of 8 cases with three meshes each, drawn from the
cheaper cases, and on an assumed order of convergence.
Only uniform refinement is considered, although refining where the error is (the wake, the near field)
would buy accuracy more cheaply.
Training cost assumes the measured single-node step time and 250 epochs at any $D$.
A large dataset needs data-parallel training to finish in weeks, which keeps the \gpuhours{} unchanged
only if larger batches need proportionally fewer steps; at a far smaller scale, our batch-size test
found no difference beyond noise (\cref{app:recipe-results}).
Meshing (12 core-hours per case on average, under 1\% of solving), pre- and post-processing, engineering
time, and the cost of the timed-out and failed solves are not counted.

\subsection{Prices and constants}

\Cref{tab:budget-prices} gives the prices; the other constants are measured.
From \aerozoo{}'s per-case records (v1.1): 6.24M mesh cells per case on average, 2,132 core-hours per
completed solve, a yield of 0.738 usable cases per completed solve, and 62 bytes stored per mesh cell
(52.2 per interior point and 90.5 per boundary face).
From its mesh study: the cost exponent within a case, 1.03, and the refinement change $d_{RG}$.
From this study: the surrogate's errors at 2,011 cases, the local data slopes, the final fit, the model
size, the 250 epochs, and the step time.

\end{document}